\def\reportfontpath{fonts/optimistic}
\PassOptionsToPackage{capitalize}{cleveref}
\documentclass[10pt,a4paper,authoryear]{nus-techreport}
\usepackage{xspace}
\usepackage{tikz}
\usetikzlibrary{arrows.meta,positioning,calc}
\usepackage{xurl}
\usepackage{mathtools}

\setlist[itemize]{leftmargin=18pt,noitemsep,topsep=2pt}
\DeclareFontShape{T1}{optimistic}{b}{it}{<->ssub * cmss/bx/sl}{}
\newcommand{\key}[1]{\textbf{\textit{#1}}}
\newcommand{\deploygpu}{workstation GPU\xspace}
\newcommand{\deploygpus}{workstation GPUs\xspace}

\AtBeginDocument{%
  \colorlet{tabhead}{reportSecondary!9!white}%
  \colorlet{tabgroup}{reportSecondary!9!white}%
  \colorlet{tabstripe}{reportSecondary!3!white}%
  \colorlet{tabours}{reportAccent!11!white}}
\newcommand{\resulthead}[1]{{\fontsize{7.5}{9}\selectfont\sffamily\bfseries\renewcommand{\arraystretch}{1}\begin{tabular}[b]{@{}c@{}}#1\end{tabular}}}
\newcommand{\tablefont}{\fontsize{7}{8.5}\selectfont}


\definecolor{wordmarkGradientStart}{HTML}{2BB3B8}
\definecolor{wordmarkGradientEnd}{HTML}{3662B8}
\reportsetup{
  accent=3570BC,secondary=374A5D,resource-layout=stacked,
  title-size=25pt,title-leading=28pt,abstract-breakable=false,
  title-author-gap=10pt,author-affiliation-gap=6pt,
  author-leading=16pt,affiliation-resource-gap=8pt,resource-role-gap=6pt
}
\tcbset{nrAbstract/.append style={top=3mm,bottom=3mm,left=6mm,right=6mm,
  before skip=4pt,after skip=6pt,
  fontupper={\fontsize{10pt}{12.6pt}\selectfont}}}
\makeatletter\def\nr@abstractsize{14pt}\makeatother

\newsavebox{\wordmarkTextBox}
\newsavebox{\wordmarkShadedBox}

\DeclareRobustCommand{\ReportWordmark}{%
  \texorpdfstring{\wordmarkBody}{PixRenderer}}
\DeclareRobustCommand{\project}{%
  \texorpdfstring{\wordmarkGradientText{\textbf{PixRenderer}}}{PixRenderer}\xspace}
\DeclareRobustCommand{\projectbi}{%
  \texorpdfstring{\wordmarkGradientText{\textbf{PixRenderer-Bi}}}{PixRenderer-Bi}\xspace}
\title{\texorpdfstring{\ReportWordmark: VAE-Free Streaming\\Generative Reference Rendering}%
  {PixRenderer: VAE-Free Streaming Generative Reference Rendering}}
\makeatletter
\newif\ifnr@authornewline
\renewcommand\reportauthor[2][]{%
  \ifdefempty{\nr@authors}{}{%
    \ifnr@authornewline\global\nr@authornewlinefalse\else\gappto\nr@authors{, }\fi}%
  \gappto\nr@authors{\nr@authorformat{#1}{#2}}%
  \ifdefempty{\nr@pdfauthors}{}{\gappto\nr@pdfauthors{, }}%
  \gappto\nr@pdfauthors{#2}}
\newcommand\reportauthorbreak{\gappto\nr@authors{\\}\global\nr@authornewlinetrue}
\makeatother
\reportauthor[1]{Guian~Fang}
\reportauthor[1]{Dongyue~Lu}
\reportauthor[2]{Shengju~Qian}
\reportauthor[2]{Hanlin~Chen}
\reportauthor[2]{Dixuan~Lin}
\reportauthorbreak
\reportauthor[3,4]{Junchao~Huang}
\reportauthor[5]{Lutao~Jiang}
\reportauthor[1]{Yuchao~Gu}
\reportauthor[2]{Xin~Wang}
\reportauthor[1]{Mike~Zheng~Shou}
\makeatletter
\renewcommand\nr@resourceformat[3]{{%
  \sffamily\small
  \makebox[1.2em][c]{\textcolor{reportAccent}{#1}}\hspace{0.4em}%
  \ifstrempty{#3}{#2}{\href{#3}{#2}}\par}}
\renewcommand\nr@resourceseparator{\vspace{1.5pt}}
\makeatother
\reportaffiliation[1]{NUS}
\reportaffiliation[2]{LIGHTSPEED}
\reportaffiliation[3]{CUHK(SZ)}
\reportaffiliation[4]{SLAI}
\reportaffiliation[5]{HKUST(GZ)}
\reportresource[project]{Project Page:~~\texttt{enderfga.cn/PixRenderer}}{https://enderfga.cn/PixRenderer}
\reportresource[code]{GitHub:~~\texttt{github.com/Enderfga/PixRenderer}}{https://github.com/Enderfga/PixRenderer}
\reportresource[models]{Weights:~~\texttt{huggingface.co/Enderfga/PixRenderer}}{https://huggingface.co/Enderfga/PixRenderer}
\abstract{Generative reference renderers turn the rough output of a game engine
or simulator into photorealistic video. Interactive use asks for
\key{efficiency}, since each chunk must appear with little delay, and for
\key{controllability}, since a reference can be anything from a precise depth map
to a few coarse boxes. The 3D VAE in current renderers works against both: it
slows down the input, tints the output with the colours of the reference, and
takes longer to decode a chunk than few-step denoising takes to generate it. We
present \project, a 5B \textbf{VAE-free streaming generative renderer} that
runs entirely without one at inference. For the input, VAE-Free In-Context
Structure Conditioning learns geometry from references with randomly changed
colours and reuses the encoded structure across denoising steps, while a
user-set \key{adherence strength} decides how closely each reference is followed,
even after distillation to four steps. For the output, a Feature-Coupled
Streaming Decoder maps the internal features of the frozen backbone straight to
pixels with 2D convolutions and fuses them over time to keep motion smooth. At
the same overall quality as an otherwise identical model with the 3D VAE,
\project runs twice as fast on a single GPU, needs nearly half the peak memory,
and responds $2.3\times$ sooner. On two \deploygpus, it reaches \textit{real
time} at $25.65$\,FPS. It also outperforms streaming renderers of similar size in
general rendering, long-horizon rollouts, and geometry-conflict control, showing
that speed need not come at the expense of quality or control.}
\AtBeginDocument{\hypersetup{%
  citecolor=reportDeepAccent,linkcolor=reportDeepAccent,urlcolor=reportDeepAccent,
  pdftitle={PixRenderer: VAE-Free Streaming Generative Reference Rendering}}}

\makeatletter

\newcommand{\reportappendix}{%
  \appendix
  \section*{Appendix}%
  \nopagebreak
  \vspace{-4pt}%
  \nopagebreak
}
\newcommand{\reportreferences}[1]{%
  \clearpage
  \begingroup
  \small
  \bibliographystyle{report-plainnat}%
  \bibliography{#1}%
  \endgroup
}
\makeatother

\AddToHookNext{shipout/foreground}{%
  \begin{tikzpicture}[remember picture,overlay]
    \node[anchor=south west,inner sep=0pt] at
      ([xshift=2.5cm,yshift=-2.42cm]current page.north west)
      {\includegraphics[height=1.3cm]{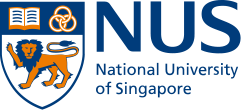}};
    \IfFileExists{assets/logo_showlab.png}{%
      \node[anchor=south east,inner sep=0pt] at
        ([xshift=-2.5cm,yshift=-2.36cm]current page.north east)
        {\includegraphics[height=1.35cm]{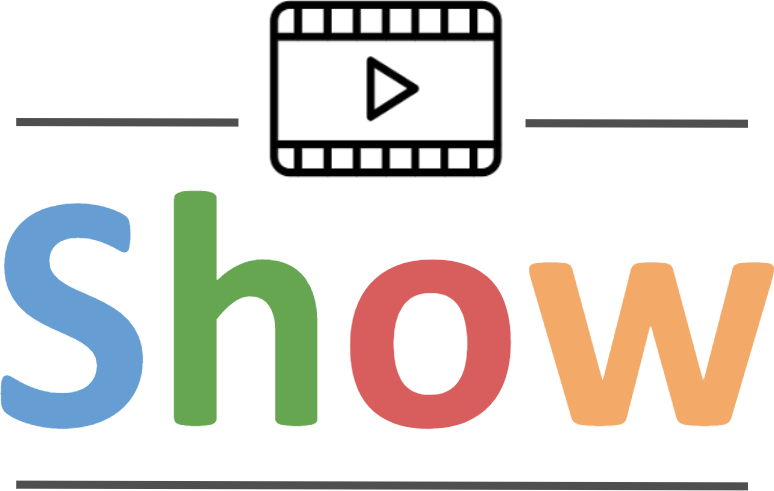}};}{}
  \end{tikzpicture}%
}

\begin{document}
  \addtocontents{toc}{\protect\setcounter{tocdepth}{-1}}%
  \enlargethispage{2.0cm}%
  \maketitle
  \vspace{-2pt}
  \begin{center}
  \includegraphics[width=\linewidth]{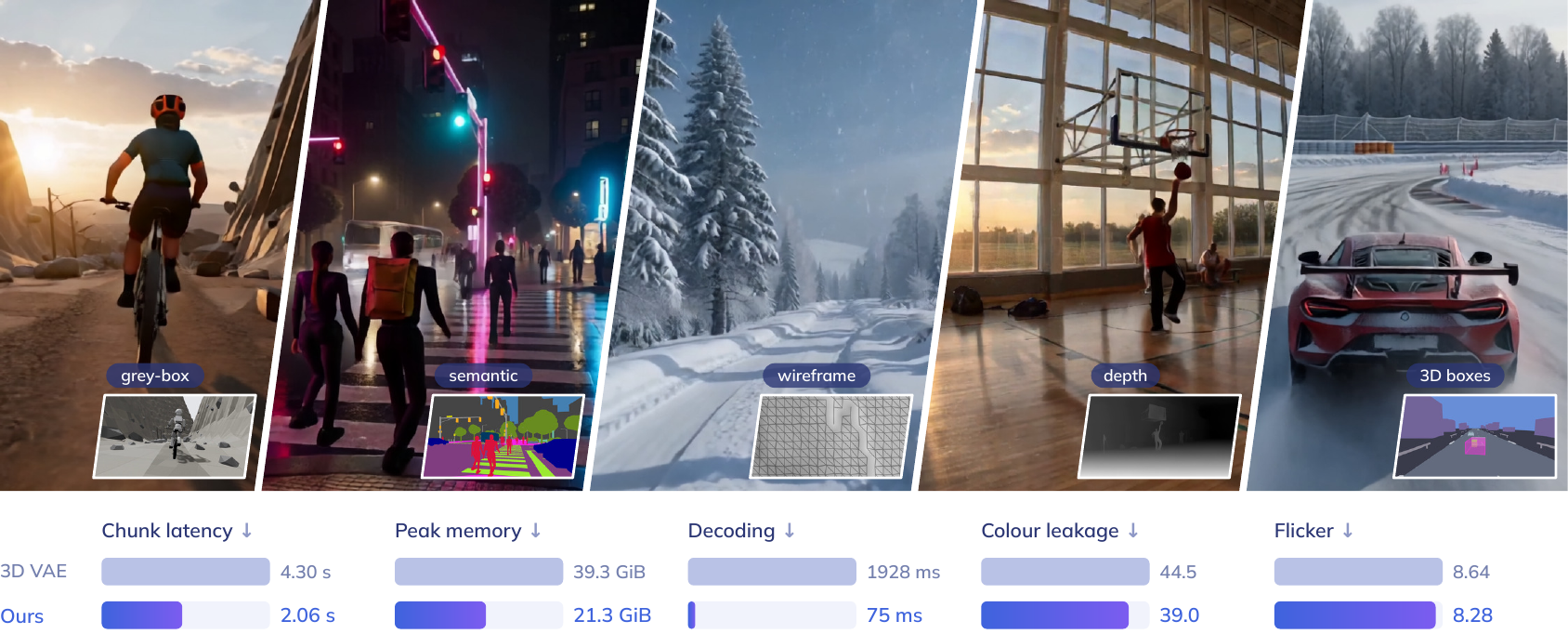}
  \vspace{-10pt}
  \captionof{figure}{\textbf{VAE-free causal streaming reference rendering with \project.}
  \textbf{Top:} Structural references of five types, shown as insets with the wireframe enlarged, guide 720p video in different styles through four causal steps with no VAE at inference.
  \textbf{Bottom:} Ours against its 3D-VAE counterpart on one GPU at an equal WorldDraft Overall of $60.38$. Flicker is the flow-warping error of the 720p decoder. On two GPUs, ours streams at $25.65$\,FPS.}
  \label{fig:teaser}
\end{center}
\vspace{2pt}
  \reportabstract
  \clearpage

\section{Introduction}
\label{sec:introduction}

Video generation is shifting from unconstrained visual synthesis toward
generative reference rendering, where game engines, simulators, and coding
agents drive scene dynamics while a video model renders photorealistic
footage~\citep{li2026generativerenderers,zhan2026magpie,chen2026cwm,alaya2026renderer}.
Interactive games, live simulation, and agent-in-the-loop authoring place two
core demands on such renderers: \key{efficiency} and
\key{controllability}. Real-time interaction requires causal chunk-by-chunk
streaming with low response latency and low single-GPU memory consumption. At
the same time, structural inputs range from pixel-exact depth maps to coarse
grey-box layouts and coloured semantic masks~\citep{luo2026worldrender}, requiring
conditioning that follows geometry at adjustable strictness without reference
colour leakage.

Existing renderers fall short on both fronts because they place a heavy
3D VAE at both ends of the diffusion backbone. On the input side,
encoding structural videos through a 3D VAE adds heavy latency and causes
arbitrary mask or box colours to leak into the rendered
video~\citep{worlddraft2026}. Worse still, prior in-context
renderers~\citep{fang2026solarrenderer,mao2026lynnrealomni2,tan2024ominicontrol}
re-process structural tokens at every denoising step and fix conditioning to a
single strictness level, forcing coarse boxes to distort character shapes. On
the output side, once distillation reduces denoising to a few steps, 3D-VAE
decoding becomes the main runtime and memory bottleneck.

We address both bottlenecks with \project, a 5B \textbf{VAE-free streaming
generative renderer} that runs neither a VAE encoder nor a VAE decoder at
inference. On the input side, our \textbf{VAE-Free In-Context Structure
Conditioning} replaces 3D-VAE reference encoding with a lightweight
colour-invariant causal encoder trained with random colour augmentation,
eliminating input VAE latency while preventing arbitrary reference colours from
leaking into the rendered video. Instead of locking conditioning to a single
strictness level, we introduce a continuous \key{adherence strength} that
relaxes structural latents with noise and survives four-step causal distillation
as a test-time control, while caching each chunk's structural keys and values
once to avoid repeating conditioning compute across denoising steps. On the
output side, our \textbf{Feature-Coupled Streaming Decoder} replaces the 3D-VAE
decoder with a compact 2D convolutional decoder that reads the frozen DiT's
final-step hidden states directly. Because last-layer hidden states retain far
finer spatial detail than compressed latents, we can keep the backbone frozen
without disturbing its distilled trajectory, while cross-frame temporal fusion
keeps motion smooth without 3D convolutions.

We evaluate \project along three aspects: \textsuperscript{1}general
rendering on WorldDraft~\citep{worlddraft2026}, \textsuperscript{2}interactive
rollouts on PROWBench~\citep{prowbench2026}, and \textsuperscript{3}controllability
on a test suite of our own. Each clip in this suite drives a character with a
coarse box, sphere, or stick figure of different proportions, which reveals
whether a renderer follows the intended motion without copying the shape of the
proxy. Against a counterpart that shares its backbone, data, and distillation but
keeps the 3D VAE at both ends, our renderer reaches comparable quality at twice
the speed and nearly half the memory, which shows that the 3D VAE is not needed
at inference for streaming reference rendering. The same decoder design also
carries over to an external streaming renderer and to an offline 4K refiner.
Our main contributions are:
\begin{itemize}
  \item We present \project, a 5B causal generative reference renderer with
  \textbf{no VAE at inference}, which doubles single-GPU streaming speed and
  nearly halves peak memory over its 3D-VAE counterpart.
  \item We introduce \textbf{VAE-Free In-Context Structure Conditioning}, which
  removes the input VAE latency, suppresses reference colour leakage, and keeps
  adherence strength adjustable at test time.
  \item We design a \textbf{Feature-Coupled Streaming Decoder}, which turns the
  hidden states of a frozen backbone into 720p video $25.7\times$ faster than
  the 3D-VAE decoder and extends to offline 4K refinement.
  \item Extensive evaluations show that our renderer leads same-scale streaming
  baselines, matches a 33B streaming renderer in interactive rollouts, and runs
  in \textit{real time} on two \deploygpus.
\end{itemize}

\section{Related Work}
\label{sec:related-work}

\noindent\textbf{Generative Reference Rendering.}
Recent systems let game engines, simulators, or coding agents specify scene
dynamics while a video model synthesizes photorealistic video from depth and
normal maps~\citep{chi2026agentgarten}, projected 3D boxes and lightweight
proxies~\citep{xu2026proxy2world,huang2026programmable}, white-box
frames~\citep{zhan2026magpie,gomeznogales2026coarsetoreal}, code-driven proxy
videos~\citep{liang2026codevideomodel,chen2026cwm}, or full
G-buffers~\citep{zeng2026rgbx,alaya2026renderer,huang2026worldrenderer,chen2026dar,liang2025diffusionrenderer}.
WorldRender~\citep{luo2026worldrender} and ContextRenderer~\citep{wang2026contextrenderer}
pair multi-fidelity proxies with historical context, and SolarRenderer~\citep{fang2026solarrenderer}
unifies multiple formats in one adapter. To inject these conditions,
branch-based adapters attach trainable
copies~\citep{nvidia2025cosmos,jiang2025vace,zhang2023controlnet} and
sequence-based controllers append condition latents alongside target
tokens~\citep{mao2026lynnrealomni2,mao2026lynnrealomninativemultimodalvideo,ju2025fulldit,fang2025frameprompt},
typically encoded by the backbone's 3D VAE or an image encoder such as
DINOv3~\citep{vast2026edenlive,simeoni2025dinov3}. Because VAE latents entangle
pseudo-colours with geometry across scales, prior renderers suffer from colour
copying and rigid adherence~\citep{worlddraft2026,lu2026orbia}. \project eliminates input-side 3D-VAE encoding through a compact causal
\key{colour-invariant structure encoder} with frame-aligned in-context
attention and one-pass structural KV caching across denoising steps.

\noindent\textbf{VAE-Free Video Generation.}
Once few-step distillation accelerates a video DiT, the 3D VAE dominates latency
and memory. One line of work makes latent decoding cheaper through tiny
autoencoders~\citep{boerbohan2025taehv,lightx2v2025}, streaming
decoders~\citep{an2026livevae,kang2026flashdecoder}, compressed 3D
VAEs~\citep{gu2026lightvae,mao2026lynnrealomni2,zhu2026flashvaed,zou2025turbovaed},
or one-step pixel diffusion~\citep{wang2026videopid}, yet these decoders still
read only the compressed latent. Pixel-space transformers remove the autoencoder
altogether~\citep{li2026jit,wang2026pixnerd,zhou2026jvt,vallaeys2026ujit,song2026pixvid},
at substantial retraining cost. Closer to our setting, direct readout methods map
the hidden states of a latent DiT to pixels:
FastFrames~\citep{fastframes2026} attaches a convolutional head to a frozen
autoregressive DiT, whereas DWD~\citep{dwd2026} and
pi-H3~\citep{chen2026pih3} unfreeze the final transformer blocks. These methods
target general generation and remove only the output decoder. In contrast,
\project keeps the entire DiT frozen during decoder training and eliminates the
3D VAE at \textit{both input and output} of a causal streaming renderer.

\noindent\textbf{Streaming Video Generation.}
Interactive video generation distills a bidirectional diffusion model into a
few-step causal
student~\citep{gu2026anyflow2,zhao2026maskforcing,gu2026anyflow,chow2026prefixopd,huang2025selfforcing,yin2025causvid}
that generates chunk by chunk with a rolling key--value cache and attention
sinks~\citep{xiao2024attentionsinks}, a design adopted by recent live world
renderers~\citep{nvidia2026streamrender,liao2026streamingcwm}, while speculative
streaming prepares possible futures before user input arrives to shorten the
response~\citep{song2026shownow}. Few-step
distillation commonly fixes a single guidance scale in the student. Guided
distillation restores this control by feeding the guidance scale to the student
as an embedding~\citep{chen2025sanasprint,meng2023guided}, and cascaded or
enhancement models expose the noise level of their visual condition as a further
control~\citep{he2024venhancer,ho2022cascaded}. For reference rendering,
however, the control users need is how closely the video follows each structural
reference. Our model therefore relaxes the structural latents with noise during
distillation and keeps \key{adherence strength} as a test-time input of its
four-step causal student.

\section{\project: A VAE-Free Reference Renderer}
\label{sec:method}

Built on the pretrained Wan2.2-TI2V-5B diffusion
transformer~\citep{wan2025wan}, \project turns a camera-aligned structural
reference video $S$, an optional appearance image $I$, a text prompt $c$, and a
user-set adherence strength $\alpha\in[\alpha_{\min},1]$ into photorealistic
720p video $V$, generated chunk by chunk. As illustrated in \cref{fig:pipeline}, our design pairs two
VAE-free modules with four-step causal distillation: \cref{sec:conditioning}
introduces \key{VAE-Free In-Context Structure Conditioning} to replace input
3D-VAE encoding with colour-invariant, $\alpha$-relaxed structural conditioning,
\cref{sec:decoder} presents a \key{Feature-Coupled Streaming Decoder} that
decodes sharp 720p frames directly from frozen backbone hidden states, and
\cref{sec:distill} details \key{Four-Step Causal Training}.

\subsection{VAE-Free In-Context Structure Conditioning}
\label{sec:conditioning}

\begin{figure}[t]
  \centering
  \includegraphics[width=\linewidth]{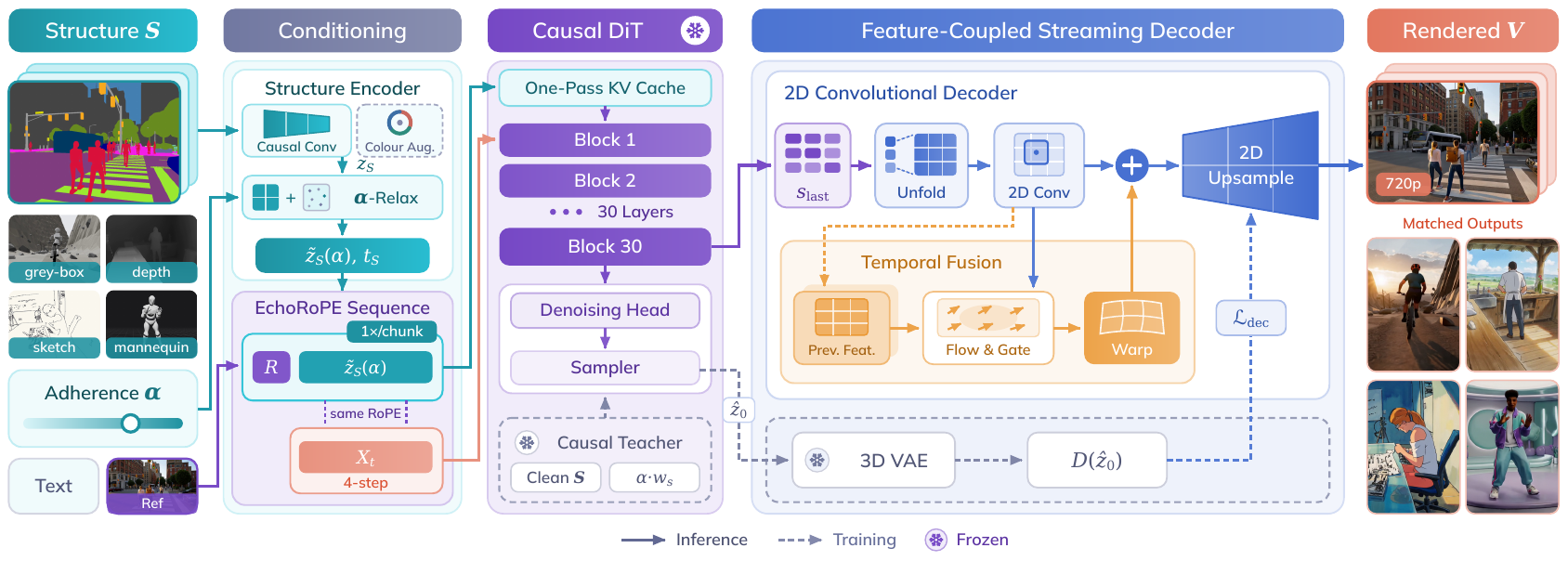}
  \caption{\textbf{Overview of \project.}
  \textbf{Left:} A $5.47$M colour-invariant causal encoder maps structural video $S$ into $\alpha$-relaxed latents $\tilde z_S(\alpha)$, aligned with reference $R$ via EchoRoPE and cached once per chunk.
  \textbf{Center:} A frozen four-step causal DiT streams $12$-frame chunks with a KV cache, trained via a clean-structure causal teacher with $\alpha$-scaled guidance.
  \textbf{Right:} On the final step only, our $26.7$M decoder maps $s_{\mathrm{last}}$ to 720p video via 2D convolutions and temporal fusion, supervised offline by 3D-VAE outputs $D(\hat z_0)$.}
  \label{fig:pipeline}
\end{figure}

Our conditioning pipeline removes the input 3D VAE while preserving geometric
alignment and adjustable control. As shown on the left of \cref{fig:pipeline},
it combines a colour-invariant causal encoder, continuous $\alpha$-relaxation,
and a frame-aligned EchoRoPE sequence with one-pass KV caching.

\noindent\textbf{Colour-Invariant Causal Structure Encoder.}
Encoding structural references $S$ through the backbone's 3D VAE adds heavy
input latency and often carries arbitrary colours from semantic segmentation
masks or 3D bounding boxes into the rendered video, causing colour leakage. We
therefore replace the 3D-VAE encoder with a compact $5.47$M causal convolutional
encoder that maps each incoming structural chunk directly into
backbone-compatible latents $z_S$ in a single forward pass, maintaining a small
temporal convolution cache across chunks for streaming inference. To prevent the
encoder from copying arbitrary reference colours, we apply \key{random colour
augmentation} during training by randomly rotating RGB colour channels while
keeping brightness fixed. Greyscale structural references such as depth maps or
wireframes remain unchanged, whereas coloured references such as semantic masks
and 3D boxes change colour across training steps, so the encoder learns
geometric edges instead of reference colours.

\noindent\textbf{Continuous Adherence Relaxation.}
Even after removing reference colours, feeding clean structural latents $z_S$
forces coarse 3D boxes and pixel-accurate depth maps to constrain object shapes
with the same strictness, which can over-constrain generation on rough inputs.
Given a user-set adherence level $\alpha\in[\alpha_{\min},1]$, we relax $z_S$
with Gaussian noise $\epsilon_S\sim\mathcal{N}(0,\mathbf{I})$ along a continuous
schedule:
\begin{equation}
  \tilde z_S(\alpha) = \alpha\,z_S + (1-\alpha)\,\epsilon_S,
  \qquad
  t_S = 1000\,(1-\alpha),
  \label{eq:alpha-relax}
\end{equation}
where $t_S$ is fed into the DiT as the per-token timestep of $\tilde z_S(\alpha)$
so the backbone knows the exact relaxation level. Setting $\alpha=1$ keeps clean
latents for strict geometric alignment, whereas lowering $\alpha$ toward
$\alpha_{\min}=0.25$ adds noise that softens rough reference boundaries while
preserving scene layout and motion.

\noindent\textbf{In-Context Alignment and One-Pass KV Caching.}
We encode the optional appearance image $I$ once with a lightweight 2D encoder
into appearance tokens $R$. Following
SolarRenderer~\citep{fang2026solarrenderer}, we concatenate $R$, the relaxed
structural latents $\tilde z_S(\alpha)$, and the noisy target video tokens $X_t$
into one sequence $[R,\,\tilde z_S(\alpha),\,X_t]$ with frame-aligned
EchoRoPE~\citep{su2021roformer,zhang2026echowm}, placing $R$ at frame index~$0$
and assigning structural and target tokens from the same frame identical
spatial--temporal coordinates. We add two extensions on top of this alignment.
First, the appearance image $I$ can serve either as the exact first frame for
continuation or as an external style reference. Learned role embeddings separate
these two modes: for continuation, the first generated frame is fixed to $I$,
whereas for an external style reference, all frames are generated freely to
follow the motion in $S$. Second, to accelerate denoising, we avoid
re-processing structural tokens at every step. Because $R$ and
$\tilde z_S(\alpha)$ do not depend on $X_t$, we mask them from attending to
$X_t$, cache their keys and values \textit{once per chunk} in a \key{One-Pass
KV Cache}, and reuse them across all four denoising steps, so that structural
tokens pass through the backbone once instead of four times.

\subsection{Feature-Coupled Streaming Decoder}
\label{sec:decoder}

Once four-step distillation speeds up denoising, decoding the compressed latent
$\hat z_0$ through a 3D VAE becomes slower than all four denoising steps
combined and dominates peak memory. Lightweight latent decoders reading only the
compressed $48$-channel latent $\hat z_0$ lose fine visual detail, whereas prior
direct-pixel heads~\citep{dwd2026,chen2026pih3} must unfreeze the final
transformer blocks and add extra regularization losses so the backbone does not
drift. We instead keep the entire DiT \textit{frozen} and read its
high-dimensional last-layer hidden state $s_{\mathrm{last}}$ right before the
output projection on the final denoising step alone. This recovers fine spatial
detail at no extra backbone cost without altering the distilled
denoising trajectory.

\noindent\textbf{2D Convolutional Upsampling with Temporal Fusion.}
Prior direct-pixel heads decode each transformer token independently into a
$32\times32$ pixel block, preventing neighbouring patches from sharing border
context and leaving visible block seams. To eliminate these seams without slow
3D convolutions, our decoder is a lightweight 2D convolutional upsampler: a
linear layer reshapes each token of $s_{\mathrm{last}}$ into a low-resolution
spatial feature map, and shared 2D residual convolutions blend features across
neighbouring patches before two $2\times$ upsampling stages produce 720p RGB
frames. However, upsampling each frame independently with 2D convolutions can
cause flicker across adjacent frames, especially at four-frame latent
boundaries. To keep consecutive frames smooth, we insert a lightweight
\textit{temporal fusion} module between the 2D convolutions and upsampling: it
caches the previous frame's feature map, estimates a 2D motion flow and a
blending gate zeroed on the first frame from the previous and current features,
warps the cached feature onto the current frame, and adds the gated result back before upsampling. Decoding each chunk's predicted latents
sequentially avoids memory spikes and replaces the $555$M 3D-VAE decoder with a
compact $26.7$M decoder.

\noindent\textbf{Offline Distillation on Matching Trajectories.}
Because four-step generated videos differ slightly from source training clips in
fine texture, supervising the decoder directly with ground-truth frames averages
over mismatched details and blurs edges. Following
FastFrames~\citep{fastframes2026}, we keep the 3D VAE offline and train our
decoder $R_\phi$ against the 3D-VAE decoding $D(\hat z_0)$ of the same latent $\hat z_0$:
\begin{equation}
  \mathcal{L}_{\mathrm{dec}}
  = \mathbb{E}\Bigl[
    \bigl\lVert R_\phi(s_{\mathrm{last}}) - D(\hat z_0)\bigr\rVert_1
    + \lambda_{\mathrm{p}}\,\mathcal{L}_{\mathrm{LPIPS}}\bigl(R_\phi(s_{\mathrm{last}}),\,D(\hat z_0)\bigr)
  \Bigr],
  \label{eq:loss-dec}
\end{equation}
where $\lambda_{\mathrm{p}}$ weights perceptual LPIPS~\citep{zhang2018lpips}
alongside $L_1$ loss. Training over short multi-frame windows teaches temporal
fusion to warp its own cached features accurately, while keeping the DiT frozen
automatically preserves the backbone's rendering quality.

\subsection{Four-Step Causal Training}
\label{sec:distill}

We train \project in four progressive stages under rectified
flow~\citep{liu2023rectifiedflow}, sampling adherence $\alpha$ throughout
training so the final four-step student retains $\alpha$ as a continuous
test-time control.

\noindent\textbf{Four-Stage Progressive Distillation.}
Stage~1 pretrains a bidirectional renderer on multi-granularity structural pairs
and aligns intermediate DiT features to a frozen DINOv3
encoder~\citep{yu2025repa,simeoni2025dinov3} so the model learns strong semantic
structure early. Stage~2 converts full attention into block-causal streaming
attention while keeping this feature alignment, after which the alignment head
is discarded at zero inference cost. Stage~3 compresses multi-step denoising
into a four-step causal generator by training it to predict multi-step average
velocities~\citep{geng2025meanflow,luo2025tdm,gu2026anyflow2}. Stage~4 freezes
the structure encoder and sharpens visual quality through distribution matching
distillation~\citep{yin2024dmd}, training the four-step student on its own
causal rollouts against an online critic and a frozen causal teacher adapted
from Stage~2.

\noindent\textbf{Adherence-Aware Teacher Guidance.}
If the Stage~4 teacher also received noisy structural inputs
$\tilde z_S(\alpha)$, its guidance would weaken and blur object boundaries at
low $\alpha$. Instead, the student and online critic receive the relaxed input
$\tilde z_S(\alpha)$, whereas the frozen teacher always reads the \textit{clean}
structural reference $S$ and scales its structural guidance linearly by
$\alpha$:
\begin{equation}
  \hat v_{\mathrm{tea}}
  = v_{\neg c,S}
  + \underbrace{w_c\,(v_{c,S} - v_{\neg c,S})}_{\text{text CFG}}
  + \underbrace{\alpha\,w_s\,(v_{c,S} - v_c)}_{\text{structure CFG}},
  \label{eq:teacher}
\end{equation}
where $v_{c,S}$ is the teacher's velocity prediction given both text $c$ and
clean structure $S$, $v_{\neg c,S}$ drops the text prompt, and $v_c$ drops the
structure. The first guidance term is standard text classifier-free guidance
with weight $w_c$, while the second applies structure guidance with weight
$\alpha w_s$, so that $w_s=0$ disables it. Because the teacher always reads clean $S$
and scales only the structure CFG term by $\alpha$, lowering $\alpha$ smoothly
relaxes geometric strictness without blurring fine visual details. Similarly, during distillation we occasionally pass the student
a style image from a different frame instead of the exact first frame, teaching
it to transfer appearance from $I$ without copying its pose. At inference,
\project streams $12$-frame chunks causally in four steps with a rolling KV
cache and one-pass structural caching.

\section{Multi-Granularity Reference Data}
\label{sec:data}

\noindent\textbf{Rendering Data and Augmentation.}
We train on the multi-granularity 720p video corpus of
SolarRenderer~\citep{fang2026solarrenderer}, introducing two adaptations for
continuous adherence control. First, we randomly relax structural references
through $\alpha$ and apply on-the-fly boundary coarsening to dense geometry maps
during training so the renderer handles both tight and loose geometry. Second, unlike SolarRenderer's fixed
per-modality prompt rules, we omit reference-type tags from text prompts so the
model infers adherence directly from the visual structure and~$\alpha$.

\noindent\textbf{Decoder Training Pairs.}
To train the streaming 2D decoder, we need paired backbone hidden states
and target 720p frames generated by our frozen four-step model. We run the
frozen model on open-source video clips from
FlashVSR+~\citep{yao2026flashvsrplus} to collect final-step hidden states
$s_{\mathrm{last}}$ and predicted latents $\hat z_0$, then decode each
$\hat z_0$ offline with the 3D VAE as the training target.

\section{Experiments}
\label{sec:experiments}

We describe the setup in \cref{sec:setup}, examine what a VAE-free renderer
gains in speed, decoding, and control in \cref{sec:efficiency}, compare rendering
systems in \cref{sec:main-results}, and ablate our designs in
\cref{sec:ablations}.

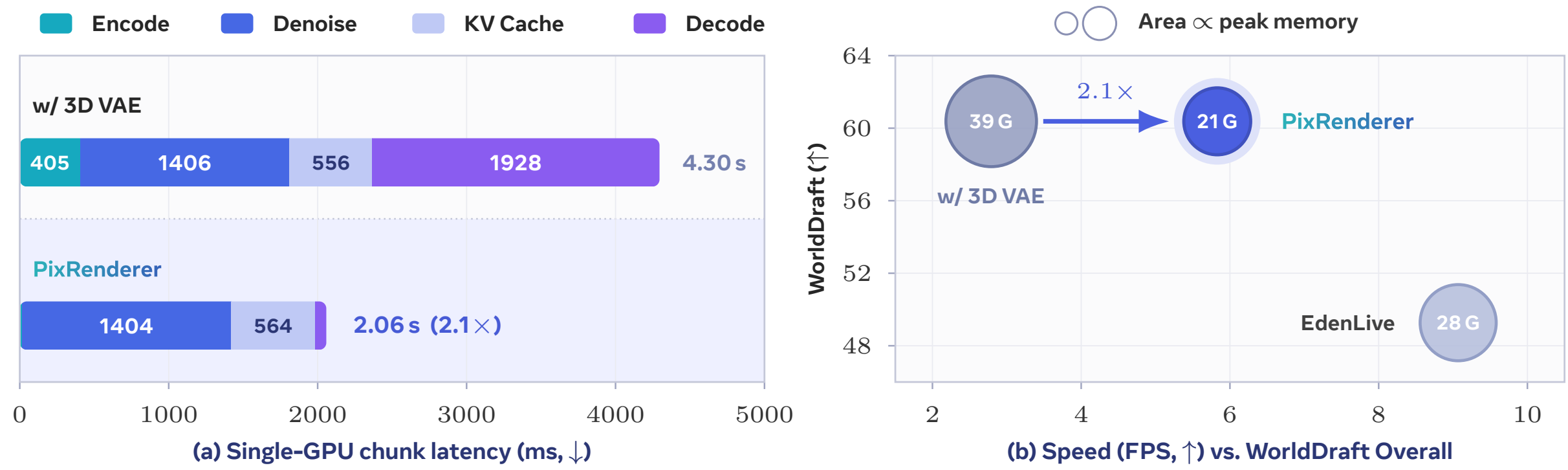
\begin{figure}[t]
  \centering
  \resizebox{\linewidth}{!}{%
  \begin{tikzpicture}[x=1cm,y=1cm,>=Latex]
    \definecolor{figInk}{HTML}{2B3674}
    \definecolor{oursTint}{HTML}{EEF0FF}
    \definecolor{segEnc}{HTML}{16A9BF}      %
    \definecolor{segDen}{HTML}{4668E4}      %
    \definecolor{segKV}{HTML}{BFC9F5}       %
    \definecolor{segDec}{HTML}{8A5CF0}      %
    \definecolor{oursBlue}{HTML}{4A5FE0}    %
    \definecolor{vaeSlate}{HTML}{7480AE}    %
    \definecolor{extGrey}{HTML}{9AA6D0}     %

    \fill[segEnc,rounded corners=1.2pt] (0.75, 4.18) rectangle (1.07, 4.38);
    \node[anchor=west,font=\sffamily\fontsize{7.0}{7.8}\selectfont,text=black!85] at (1.14, 4.28) {Encode};
    \fill[segDen,rounded corners=1.2pt] (2.55, 4.18) rectangle (2.87, 4.38);
    \node[anchor=west,font=\sffamily\fontsize{7.0}{7.8}\selectfont,text=black!85] at (2.94, 4.28) {Denoise};
    \fill[segKV,rounded corners=1.2pt]  (4.45, 4.18) rectangle (4.77, 4.38);
    \node[anchor=west,font=\sffamily\fontsize{7.0}{7.8}\selectfont,text=black!85] at (4.84, 4.28) {KV Cache};
    \fill[segDec,rounded corners=1.2pt] (6.65, 4.18) rectangle (6.97, 4.38);
    \node[anchor=west,font=\sffamily\fontsize{7.0}{7.8}\selectfont,text=black!85] at (7.04, 4.28) {Decode};

    \fill[figInk!2!white] (0.55, 0.72) rectangle (7.95, 3.96);
    \fill[oursTint]      (0.55, 0.72) rectangle (7.95, 2.34);
    \draw[figInk!30,densely dotted,line width=0.45pt] (0.55, 2.34) -- (7.95, 2.34);

    \foreach \ms/\xpos in {0/0.55, 1000/2.03, 2000/3.51, 3000/4.99, 4000/6.47, 5000/7.95} {
      \draw[figInk!10,line width=0.32pt] (\xpos, 0.72) -- (\xpos, 3.96);
      \draw[figInk!45,line width=0.45pt] (\xpos, 0.72) -- (\xpos, 0.65);
      \node[anchor=north,font=\fontsize{6.8}{7.6}\selectfont,text=black!80] at (\xpos, 0.60) {$\ms$};
    }

    \node[anchor=west,inner sep=0pt,font=\sffamily\bfseries\fontsize{6.9}{7.7}\selectfont,text=black!85] at (0.67, 3.46) {w/ 3D VAE};

    \begin{scope}
    \clip[rounded corners=2pt] (0.550, 2.66) rectangle (6.907, 3.14);
    \fill[segEnc] (0.550, 2.66) rectangle (1.149, 3.14);
    \node[font=\sffamily\bfseries\fontsize{6.3}{7.1}\selectfont,text=white] at (0.850, 2.90) {405};
    \fill[segDen] (1.149, 2.66) rectangle (3.230, 3.14);
    \node[font=\sffamily\bfseries\fontsize{6.8}{7.6}\selectfont,text=white] at (2.190, 2.90) {1406};
    \fill[segKV]  (3.230, 2.66) rectangle (4.053, 3.14);
    \node[font=\sffamily\bfseries\fontsize{6.3}{7.1}\selectfont,text=figInk] at (3.642, 2.90) {556};
    \fill[segDec] (4.053, 2.66) rectangle (6.907, 3.14);
    \node[font=\sffamily\bfseries\fontsize{6.9}{7.7}\selectfont,text=white] at (5.480, 2.90) {1928};
    \end{scope}
    \node[anchor=west,font=\sffamily\bfseries\fontsize{7.0}{7.8}\selectfont,text=vaeSlate] at (7.01, 2.90) {4.30\,s};

    \node[anchor=west,inner sep=0pt,font=\sffamily\bfseries\fontsize{7.0}{7.8}\selectfont,text=oursBlue!95!black] at (0.67, 1.84) {\project};

    \begin{scope}
    \clip[rounded corners=2pt] (0.550, 1.04) rectangle (3.596, 1.52);
    \fill[segEnc] (0.550, 1.04) rectangle (0.572, 1.52);
    \fill[segDen] (0.572, 1.04) rectangle (2.650, 1.52);
    \node[font=\sffamily\bfseries\fontsize{6.8}{7.6}\selectfont,text=white] at (1.611, 1.28) {1404};
    \fill[segKV]  (2.650, 1.04) rectangle (3.485, 1.52);
    \node[font=\sffamily\bfseries\fontsize{6.3}{7.1}\selectfont,text=figInk] at (3.068, 1.28) {564};
    \fill[segDec] (3.485, 1.04) rectangle (3.596, 1.52);

    \end{scope}
    \node[anchor=west,font=\sffamily\bfseries\fontsize{7.4}{8.2}\selectfont,text=oursBlue!95!black]
      at (3.74, 1.28) {2.06\,s \ (2.1${\times}$)};

    \draw[figInk!28,line width=0.5pt] (0.55, 0.72) rectangle (7.95, 3.96);
    \node[font=\sffamily\bfseries\fontsize{7.4}{8.4}\selectfont,text=figInk]
      at (4.25, 0.02) {(a) Single-GPU chunk latency (ms, $\downarrow$)};

    \draw[figInk!55,line width=0.55pt] (10.95, 4.28) circle[radius=0.11cm];
    \draw[figInk!55,line width=0.55pt] (11.28, 4.28) circle[radius=0.165cm];
    \node[anchor=west,font=\sffamily\fontsize{6.9}{7.8}\selectfont,text=black!80]
      at (11.54, 4.28) {Area $\propto$ peak memory};

    \fill[figInk!2!white] (9.25, 0.72) rectangle (15.90, 3.96);
    \foreach \fps/\xpos in {2/9.619, 4/11.097, 6/12.575, 8/14.053, 10/15.531} {
      \draw[figInk!10,line width=0.32pt] (\xpos, 0.72) -- (\xpos, 3.96);
      \draw[figInk!45,line width=0.45pt] (\xpos, 0.72) -- (\xpos, 0.65);
      \node[anchor=north,font=\fontsize{6.8}{7.6}\selectfont,text=black!80] at (\xpos, 0.60) {$\fps$};
    }
    \foreach \wdval/\ypos in {48/1.08, 52/1.80, 56/2.52, 60/3.24, 64/3.96} {
      \draw[figInk!10,line width=0.32pt] (9.25, \ypos) -- (15.90, \ypos);
      \draw[figInk!45,line width=0.45pt] (9.25, \ypos) -- (9.18, \ypos);
      \node[anchor=east,font=\fontsize{6.8}{7.6}\selectfont,text=black!80] at (9.14, \ypos) {$\wdval$};
    }

    \fill[vaeSlate!74!white,fill opacity=0.90] (10.203, 3.308) circle[radius=0.45cm];
    \draw[vaeSlate!95!black,line width=0.85pt] (10.203, 3.308) circle[radius=0.45cm];
    \node[font=\sffamily\bfseries\fontsize{6.3}{7.1}\selectfont,text=white]
      at (10.203, 3.308) {39\,G};
    \node[anchor=north,font=\sffamily\bfseries\fontsize{6.8}{7.6}\selectfont,text=vaeSlate!95!black]
      at (10.203, 2.77) {w/ 3D VAE};

    \fill[extGrey!72!white,fill opacity=0.88] (14.843, 1.309) circle[radius=0.378cm];
    \draw[extGrey!95!black,line width=0.85pt] (14.843, 1.309) circle[radius=0.378cm];
    \node[font=\sffamily\bfseries\fontsize{6.3}{7.1}\selectfont,text=white]
      at (14.843, 1.309) {28\,G};
    \node[anchor=east,font=\sffamily\bfseries\fontsize{6.8}{7.6}\selectfont,text=black!75]
      at (14.34, 1.309) {EdenLive};

    \fill[oursBlue!18!white] (12.449, 3.308) circle[radius=0.43cm];
    \fill[oursBlue]          (12.449, 3.308) circle[radius=0.332cm];
    \draw[oursBlue!85!black,line width=0.9pt] (12.449, 3.308) circle[radius=0.332cm];
    \node[font=\sffamily\bfseries\fontsize{6.3}{7.1}\selectfont,text=white]
      at (12.449, 3.308) {21\,G};
    \node[anchor=west,font=\sffamily\bfseries\fontsize{7.2}{8.0}\selectfont,text=oursBlue!95!black]
      at (12.96, 3.308) {\project};

    \draw[oursBlue,line width=1.3pt,->] (10.72, 3.308) -- (11.98, 3.308);
    \node[anchor=south,font=\sffamily\bfseries\fontsize{6.6}{7.4}\selectfont,text=oursBlue!95!black]
      at (11.35, 3.38) {$2.1{\times}$};

    \draw[figInk!28,line width=0.5pt] (9.25, 0.72) rectangle (15.90, 3.96);
    \node[rotate=90,font=\sffamily\fontsize{7.0}{7.8}\selectfont,text=black!85]
      at (8.48, 2.34) {WorldDraft ($\uparrow$)};
    \node[font=\sffamily\bfseries\fontsize{7.4}{8.4}\selectfont,text=figInk]
      at (12.575, 0.02) {(b) Speed (FPS, $\uparrow$) vs.\ WorldDraft Overall};
  \end{tikzpicture}}%
  \caption{\textbf{Single-GPU streaming efficiency and quality at 1280\,$\times$\,704.}
  (a)~BF16 latency breakdown of one $12$-frame causal chunk. The response latency, measured from the last input frame of a chunk to its last output frame, drops from $3.94$\,s with the 3D VAE to $1.71$\,s without it ($2.3\times$).
  (b)~Single-GPU speed versus WorldDraft Overall, with bubble area proportional to peak memory.}
  \label{fig:efficiency}
\end{figure}

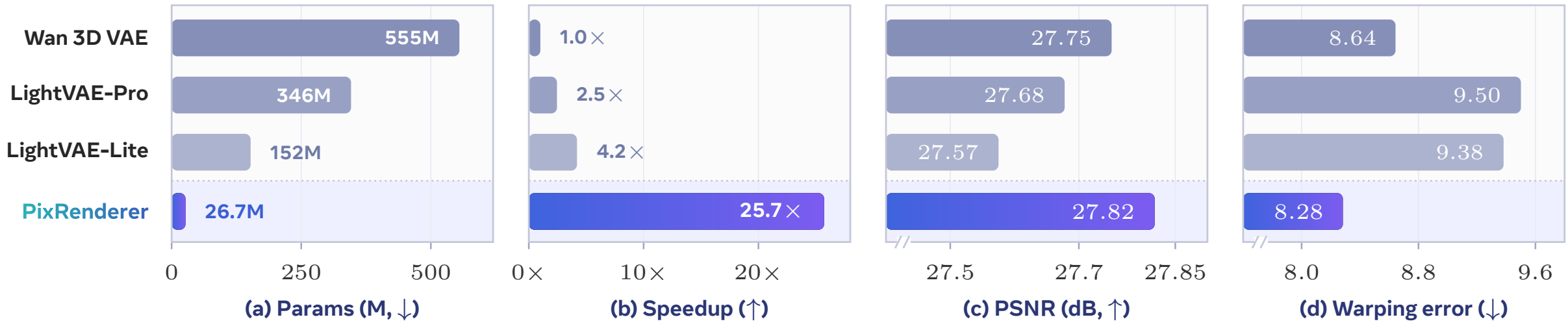
\begin{figure}[t]
  \centering
  \resizebox{\linewidth}{!}{%
  \begin{tikzpicture}[x=1cm,y=1cm,>=Latex]
    \definecolor{figInk}{HTML}{2B3674}
    \definecolor{oursTint}{HTML}{EEF0FF}
    \definecolor{vaeHeavy}{HTML}{7480AE}     %
    \definecolor{oursBar}{HTML}{3E63DD}      %
    \definecolor{oursEnd}{HTML}{7C5CF0}

    \node[anchor=east,font=\sffamily\fontsize{6.6}{7.4}\selectfont,text=black!85] at (2.18, 2.52) {Wan 3D VAE};
    \node[anchor=east,font=\sffamily\fontsize{6.6}{7.4}\selectfont,text=black!85] at (2.18, 1.96) {LightVAE-Pro};
    \node[anchor=east,font=\sffamily\fontsize{6.6}{7.4}\selectfont,text=black!85] at (2.18, 1.40) {LightVAE-Lite};

    \node[anchor=east,font=\sffamily\bfseries\fontsize{6.8}{7.6}\selectfont,text=oursBar!95!black] at (2.18, 0.82) {\project};

    \fill[figInk!2!white] (2.28, 0.52) rectangle (5.43, 2.84);
    \fill[oursTint]      (2.28, 0.52) rectangle (5.43, 1.12);
    \foreach \pm/\xpos in {0/2.28, 250/3.550, 500/4.820} {
      \draw[figInk!10,line width=0.32pt] (\xpos, 0.52) -- (\xpos, 2.84);
      \draw[figInk!45,line width=0.45pt] (\xpos, 0.52) -- (\xpos, 0.45);
      \node[anchor=north,font=\fontsize{6.2}{7.0}\selectfont,text=black!80] at (\xpos, 0.42) {$\pm$};
    }
    \draw[figInk!30,densely dotted,line width=0.45pt] (2.28, 1.12) -- (5.43, 1.12);

    \fill[vaeHeavy!88!white,rounded corners=1.6pt] (2.28, 2.34) rectangle (5.100, 2.70);
    \node[anchor=east,font=\sffamily\bfseries\fontsize{6.0}{6.8}\selectfont,text=white] at (5.03, 2.52) {555M};
    \fill[vaeHeavy!74!white,rounded corners=1.6pt] (2.28, 1.78) rectangle (4.038, 2.14);
    \node[anchor=east,font=\sffamily\bfseries\fontsize{6.0}{6.8}\selectfont,text=white] at (3.97, 1.96) {346M};
    \fill[vaeHeavy!60!white,rounded corners=1.6pt] (2.28, 1.22) rectangle (3.054, 1.58);
    \node[anchor=west,font=\sffamily\bfseries\fontsize{6.0}{6.8}\selectfont,text=vaeHeavy!95!black] at (3.12, 1.40) {152M};

    \fill[left color=oursBar,right color=oursEnd,rounded corners=1.6pt] (2.28, 0.64) rectangle (2.416, 1.00);
    \node[anchor=west,font=\sffamily\bfseries\fontsize{6.2}{7.0}\selectfont,text=oursBar!95!black] at (2.48, 0.82) {26.7M};

    \draw[figInk!28,line width=0.5pt] (2.28, 0.52) rectangle (5.43, 2.84);
    \node[font=\sffamily\bfseries\fontsize{6.8}{7.6}\selectfont,text=figInk]
      at (3.855, -0.14) {(a) Params (M, $\downarrow$)};

    \fill[figInk!2!white] (5.78, 0.52) rectangle (8.93, 2.84);
    \fill[oursTint]      (5.78, 0.52) rectangle (8.93, 1.12);
    \foreach \sp/\xpos in {0/5.78, 10/6.905, 20/8.030} {
      \draw[figInk!10,line width=0.32pt] (\xpos, 0.52) -- (\xpos, 2.84);
      \draw[figInk!45,line width=0.45pt] (\xpos, 0.52) -- (\xpos, 0.45);
      \node[anchor=north,font=\fontsize{6.2}{7.0}\selectfont,text=black!80] at (\xpos, 0.42) {$\sp{\times}$};
    }
    \draw[figInk!30,densely dotted,line width=0.45pt] (5.78, 1.12) -- (8.93, 1.12);

    \fill[vaeHeavy!88!white,rounded corners=1.6pt] (5.78, 2.34) rectangle (5.893, 2.70);
    \node[anchor=west,font=\sffamily\bfseries\fontsize{6.0}{6.8}\selectfont,text=vaeHeavy!95!black] at (5.96, 2.52) {1.0${\times}$};
    \fill[vaeHeavy!74!white,rounded corners=1.6pt] (5.78, 1.78) rectangle (6.056, 2.14);
    \node[anchor=west,font=\sffamily\bfseries\fontsize{6.0}{6.8}\selectfont,text=vaeHeavy!95!black] at (6.12, 1.96) {2.5${\times}$};
    \fill[vaeHeavy!60!white,rounded corners=1.6pt] (5.78, 1.22) rectangle (6.252, 1.58);
    \node[anchor=west,font=\sffamily\bfseries\fontsize{6.0}{6.8}\selectfont,text=vaeHeavy!95!black] at (6.32, 1.40) {4.2${\times}$};

    \fill[left color=oursBar,right color=oursEnd,rounded corners=1.6pt] (5.78, 0.64) rectangle (8.674, 1.00);
    \node[anchor=east,font=\sffamily\bfseries\fontsize{6.3}{7.1}\selectfont,text=white] at (8.60, 0.82) {25.7${\times}$};

    \draw[figInk!28,line width=0.5pt] (5.78, 0.52) rectangle (8.93, 2.84);
    \node[font=\sffamily\bfseries\fontsize{6.8}{7.6}\selectfont,text=figInk]
      at (7.355, -0.14) {(b) Speedup ($\uparrow$)};

    \fill[figInk!2!white] (9.28, 0.52) rectangle (12.43, 2.84);
    \fill[oursTint]      (9.28, 0.52) rectangle (12.43, 1.12);
    \foreach \db/\xpos in {27.5/9.91, 27.7/11.17, 27.85/12.115} {
      \draw[figInk!10,line width=0.32pt] (\xpos, 0.52) -- (\xpos, 2.84);
      \draw[figInk!45,line width=0.45pt] (\xpos, 0.52) -- (\xpos, 0.45);
      \node[anchor=north,font=\fontsize{6.2}{7.0}\selectfont,text=black!80] at (\xpos, 0.42) {$\db$};
    }
    \draw[figInk!30,densely dotted,line width=0.45pt] (9.28, 1.12) -- (12.43, 1.12);

    \fill[vaeHeavy!88!white,rounded corners=1.6pt] (9.28, 2.34) rectangle (11.491, 2.70);
    \node[anchor=east,font=\sffamily\bfseries\fontsize{6.0}{6.8}\selectfont,text=white] at (11.42, 2.52) {$27.75$};
    \fill[vaeHeavy!74!white,rounded corners=1.6pt] (9.28, 1.78) rectangle (11.031, 2.14);
    \node[anchor=east,font=\sffamily\bfseries\fontsize{6.0}{6.8}\selectfont,text=white] at (10.96, 1.96) {$27.68$};
    \fill[vaeHeavy!60!white,rounded corners=1.6pt] (9.28, 1.22) rectangle (10.383, 1.58);
    \node[anchor=east,font=\sffamily\bfseries\fontsize{6.0}{6.8}\selectfont,text=white] at (10.31, 1.40) {$27.57$};

    \fill[left color=oursBar,right color=oursEnd,rounded corners=1.6pt] (9.28, 0.64) rectangle (11.913, 1.00);
    \node[anchor=east,font=\sffamily\bfseries\fontsize{6.2}{7.0}\selectfont,text=white] at (11.84, 0.82) {$27.82$};

    \draw[figInk!28,line width=0.5pt] (9.28, 0.52) rectangle (12.43, 2.84);
    \fill[white] (9.39, 0.47) rectangle (9.52, 0.57);
    \draw[figInk!28,line width=0.5pt] (9.37, 0.46) -- (9.43, 0.58) (9.45, 0.46) -- (9.51, 0.58);
    \node[font=\sffamily\bfseries\fontsize{6.8}{7.6}\selectfont,text=figInk]
      at (10.855, -0.14) {(c) PSNR (dB, $\uparrow$)};

    \fill[figInk!2!white] (12.78, 0.52) rectangle (15.93, 2.84);
    \fill[oursTint]      (12.78, 0.52) rectangle (15.93, 1.12);
    \foreach \ew/\xpos in {8.0/13.353, 8.8/14.498, 9.6/15.644} {
      \draw[figInk!10,line width=0.32pt] (\xpos, 0.52) -- (\xpos, 2.84);
      \draw[figInk!45,line width=0.45pt] (\xpos, 0.52) -- (\xpos, 0.45);
      \node[anchor=north,font=\fontsize{6.2}{7.0}\selectfont,text=black!80] at (\xpos, 0.42) {$\ew$};
    }
    \draw[figInk!30,densely dotted,line width=0.45pt] (12.78, 1.12) -- (15.93, 1.12);

    \fill[vaeHeavy!88!white,rounded corners=1.6pt] (12.78, 2.34) rectangle (14.273, 2.70);
    \node[anchor=east,font=\sffamily\bfseries\fontsize{6.0}{6.8}\selectfont,text=white] at (14.21, 2.52) {$8.64$};
    \fill[vaeHeavy!74!white,rounded corners=1.6pt] (12.78, 1.78) rectangle (15.502, 2.14);
    \node[anchor=east,font=\sffamily\bfseries\fontsize{6.0}{6.8}\selectfont,text=white] at (15.43, 1.96) {$9.50$};
    \fill[vaeHeavy!60!white,rounded corners=1.6pt] (12.78, 1.22) rectangle (15.332, 1.58);
    \node[anchor=east,font=\sffamily\bfseries\fontsize{6.0}{6.8}\selectfont,text=white] at (15.26, 1.40) {$9.38$};

    \fill[left color=oursBar,right color=oursEnd,rounded corners=1.6pt] (12.78, 0.64) rectangle (13.757, 1.00);
    \node[anchor=east,font=\sffamily\bfseries\fontsize{6.2}{7.0}\selectfont,text=white] at (13.69, 0.82) {$8.28$};

    \draw[figInk!28,line width=0.5pt] (12.78, 0.52) rectangle (15.93, 2.84);
    \fill[white] (12.89, 0.47) rectangle (13.02, 0.57);
    \draw[figInk!28,line width=0.5pt] (12.87, 0.46) -- (12.93, 0.58) (12.95, 0.46) -- (13.01, 0.58);
    \node[font=\sffamily\bfseries\fontsize{6.8}{7.6}\selectfont,text=figInk]
      at (14.355, -0.14) {(d) Warping error ($\downarrow$)};
  \end{tikzpicture}}%
  \caption{\textbf{Size, speed, and fidelity of 720p decoders.}
  All decoders run on the same $52$ causal trajectories, and speedups are relative to Wan 3D VAE. The warping error $E_{\text{warp}}$ measures flicker between flow-aligned frames.}
  \label{fig:vae-tradeoff}
\end{figure}

\subsection{Experimental Setup}
\label{sec:setup}

\noindent\textbf{Benchmarks and Metrics.}
We evaluate four aspects. \textsuperscript{1}\key{General rendering and
appearance conflict} use the $432$ cases of WorldDraft~\citep{worlddraft2026},
which cross coarse boxes, meshes, and detailed previsualizations with neutral,
aligned, and conflicting prompts. We report its official Overall score with
world preservation WP, rendering fidelity RF, visual quality VQ, and appearance
persistence AP, together with the colour leakage $\text{SL}_{P_2}$ on detailed
references under conflicting prompts. \textsuperscript{2}\key{Interactive and
long-horizon rendering} uses the five subsets of
PROWBench~\citep{prowbench2026} with official judge scores.
\textsuperscript{3}\key{Geometry conflict} uses our suite of $256$ clips, in
which a coarse proxy and the character image disagree in body proportions, to test
whether structure can be followed without being copied. \textsuperscript{4}\key{Pixel decoding} is measured on $52$ causal
trajectories disjoint from decoder training, with PSNR and LPIPS for
fidelity and Seam32 for block seams. Flicker is measured by the flow-warping error
$E_{\text{warp}}$, the difference that remains after each frame is aligned to the
next by optical flow.

\noindent\textbf{Baselines.}
Our main controlled baseline is the \key{3D-VAE counterpart}, which shares
our backbone, data, and four-stage distillation but keeps Wan 3D
VAE~\citep{wan2025wan} at both ends. We also report \projectbi, our offline
bidirectional four-step variant. External renderers include 5B
EdenLive~\citep{vast2026edenlive} in its causal four-step and offline $48$-step
versions, $50$-step $1.3$B VACE~\citep{jiang2025vace}, and
SolarRenderer~\citep{fang2026solarrenderer} as a much larger 33B reference. For
pixel decoding, we compare with the compressed 3D VAEs LightVAE-Pro and
LightVAE-Lite~\citep{gu2026lightvae}, and with two hidden-state decoders
that follow FastFrames~\citep{fastframes2026} and DWD~\citep{dwd2026} on our
backbone.

\begin{figure}[t]
  \centering
  \includegraphics[width=\linewidth]{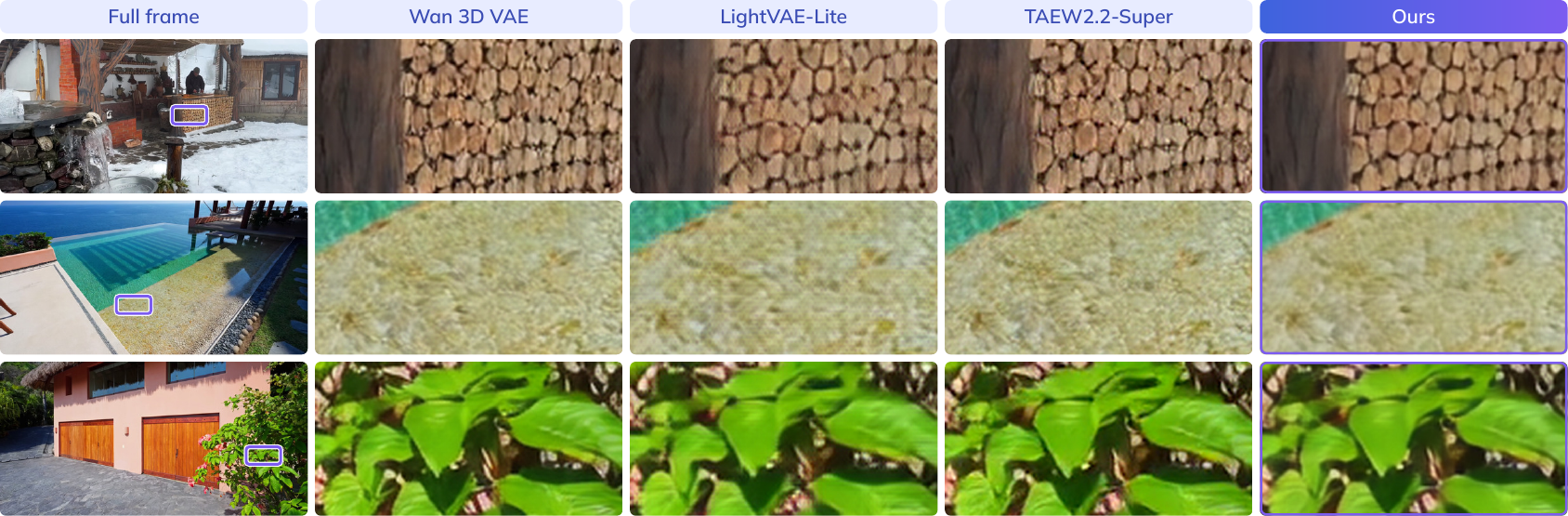}
  \caption{\textbf{Qualitative 720p pixel decoding on shared causal trajectories.}
  Boxes mark the enlarged regions. Our $26.7$M decoder stays close to the $555$M Wan 3D VAE and avoids the grid artefacts of $152$M LightVAE-Lite.}
  \label{fig:qual-decoding}
\end{figure}

\begin{figure}[t]
  \centering
  \includegraphics[width=\linewidth]{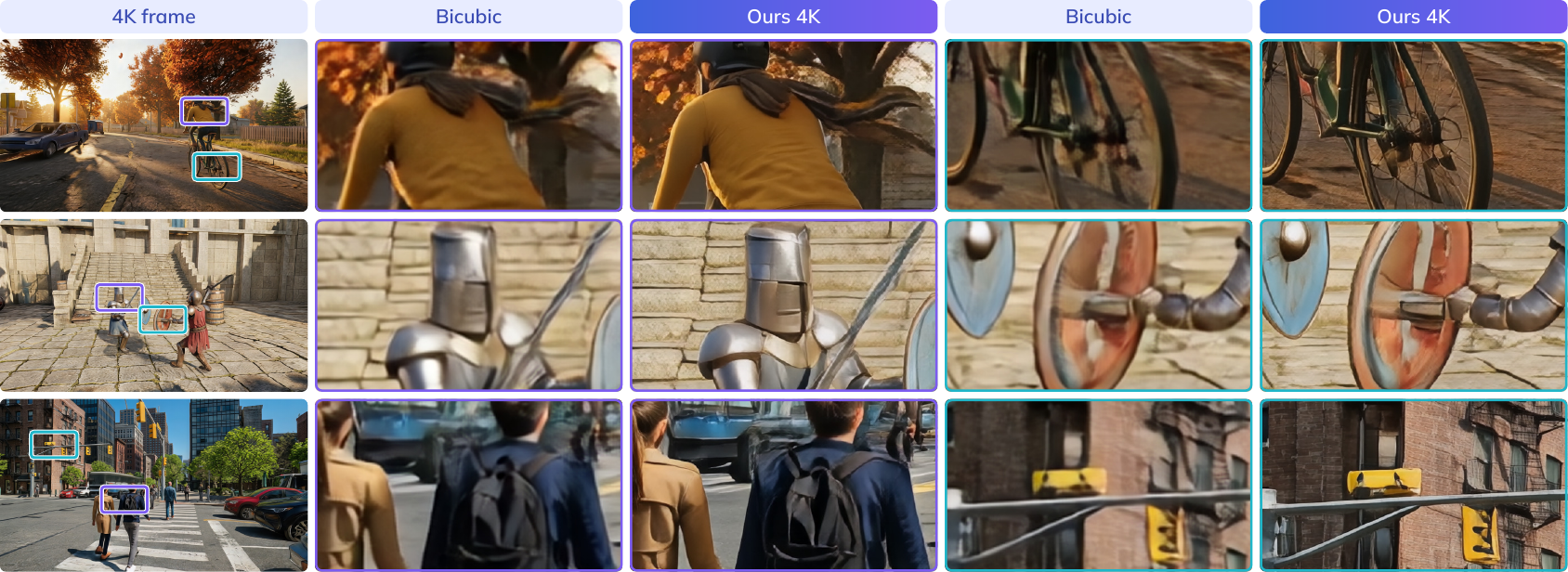}
  \caption{\textbf{Offline 4K refinement after 720p streaming.}
  FlashVSR-v1.1 Tiny with our $4.71$M hidden-state decoder sharpens hair, wheel spokes, metallic armour, and brick seams that remain blurred under bicubic upsampling.}
  \label{fig:qual-4k}
\end{figure}

\noindent\textbf{Implementation Details.}
By default, our model streams $12$-frame chunks at $1280\times704$ and $24$\,fps
in four causal steps at $\alpha=1$, with a cache of nine recent and three sink
latents. Single-GPU efficiency is measured in BF16 on one \deploygpu, where the
3D-VAE counterpart also uses cached causal decoding. Benchmark scores are
averaged over three runs, and implementation details, extended studies, and
evaluation protocols are provided in the appendix.

\subsection{Efficiency and Control without a 3D VAE}
\label{sec:efficiency}

\noindent\textbf{Streaming on One and Two GPUs.}
Removing the 3D VAE at both ends doubles single-GPU streaming speed. As shown in
\cref{fig:efficiency}(a), once distillation has reduced denoising to four steps,
3D-VAE encoding and decoding together take longer than denoising itself. Our
causal encoder and streaming decoder make both stages nearly negligible, so that
the chunk latency falls from $4.30$\,s to $2.06$\,s and is dominated by the
backbone. The gain does not come at the cost of quality, since
\cref{fig:efficiency}(b) places our model level with its 3D-VAE counterpart on
WorldDraft at $21$ instead of $39$\,GiB of peak memory. Streaming EdenLive runs
faster because it adds no structural tokens to the sequence, yet it needs more
memory than ours and scores far lower on WorldDraft. When pipelined
across two \deploygpus, our model reaches $25.65$\,FPS and thus exceeds the
$24$\,fps playback rate in \textit{real time}.

\noindent\textbf{Pixel Decoding versus 3D VAEs.}
Reading hidden states allows a small 2D decoder to replace a 3D VAE at matching
fidelity. In \cref{fig:vae-tradeoff}, our decoder runs $25.7\times$ faster than
Wan 3D VAE, whereas the fastest compressed 3D VAE reaches $4.2\times$, and it
attains the highest PSNR and the lowest flow-warping error of the four decoders.
Compressed 3D VAEs still have to recover every frame from the compact latent, so
shrinking them further may cost detail. The last hidden state of
the backbone carries much richer spatial features, which leaves only
upsampling and temporal alignment to the decoder. The visual results in
\cref{fig:qual-decoding} agree with this reading: ours stays close to Wan 3D VAE
on stacked wood, pebbles, and foliage, where LightVAE-Lite shows grid artefacts
and blurring.

\begin{table}[t]
\centering
\caption{\textbf{Comparison on WorldDraft for general rendering and appearance-conflict control.}
Top: official leaderboard. Middle and bottom: controlled runs at $\alpha=1$ with no first frame. Best in bold, second best underlined.}
\label{tab:worlddraft}
\tablefont
\setlength{\tabcolsep}{2.2pt}
\renewcommand{\arraystretch}{1.12}
\begin{tabularx}{\linewidth}{l c *{6}{>{\centering\arraybackslash}X}}
\toprule
\rowcolor{tabhead}
\resulthead{Method} & \resulthead{Size} & \resulthead{Overall$\uparrow$} & \resulthead{WP$\uparrow$} & \resulthead{RF$\uparrow$} & \resulthead{VQ$\uparrow$} & \resulthead{AP$\uparrow$} & \resulthead{SL$_{P_2}$$\downarrow$}\\
\midrule
\rowcolor{tabgroup}
\multicolumn{8}{l}{\textbf{Official leaderboard}}\\
LynnReal-Omni 2.0~\citeyearpar{mao2026lynnrealomni2} & 32B & $\mathbf{66.81}$ & $52.75$ & $\mathbf{82.64}$ & $61.90$ & $\mathbf{78.44}$ & --\\
\rowcolor{tabstripe}
LynnReal-Omni 1.0~\citeyearpar{mao2026lynnrealomninativemultimodalvideo} & 32B & \underline{\textit{64.89}} & $60.52$ & $75.51$ & \underline{\textit{65.48}} & $68.41$ & --\\
Seedance 2.5~\citeyearpar{bytedance2026seedance25} & -- & $64.73$ & $58.66$ & $75.55$ & $63.10$ & $69.20$ & --\\
\rowcolor{tabstripe}
MiniMax-H3~\citeyearpar{minimax2026h3} & 33B & $63.63$ & $50.70$ & $76.38$ & $64.06$ & $70.32$ & --\\
Wan 3.0~\citeyearpar{alibaba2026wan3} & -- & $63.36$ & $44.37$ & \underline{\textit{80.40}} & $\mathbf{66.92}$ & \underline{\textit{75.41}} & --\\
\rowcolor{tabstripe}
Bernini-R~\citeyearpar{bernini2026} & 14B & $62.97$ & $\mathbf{61.81}$ & $72.41$ & $63.88$ & $64.80$ & --\\
Wan2.2-VACE~\citeyearpar{jiang2025vace} & 14B & $62.43$ & $60.52$ & $70.25$ & $64.11$ & $62.09$ & --\\
\rowcolor{tabstripe}
C2R~\citeyearpar{gomeznogales2026coarsetoreal} & 14B & $61.10$ & $53.05$ & $71.14$ & $65.14$ & $64.96$ & --\\
VINO~\citeyearpar{chen2026vino} & 13B & $59.78$ & $52.83$ & $67.95$ & $63.43$ & $60.38$ & --\\
\rowcolor{tabstripe}
UniVideo~\citeyearpar{wei2025univideo} & 13B & $57.82$ & $53.34$ & $67.31$ & $63.01$ & $59.10$ & --\\
OmniWeaving~\citeyearpar{pan2026omniweaving} & 8.3B & $57.62$ & \underline{\textit{61.61}} & $66.37$ & $62.02$ & $58.01$ & --\\
\rowcolor{tabstripe}
Wan2.1-VACE~\citeyearpar{jiang2025vace} & 14B & $56.89$ & $60.97$ & $60.86$ & $60.78$ & $51.68$ & --\\
\midrule
\rowcolor{tabgroup}
\multicolumn{8}{l}{\textbf{Offline renderers}}\\
\rowcolor{black!4}
\textcolor{black!60}{SolarRenderer~\citeyearpar{fang2026solarrenderer}} & \textcolor{black!60}{33B} & \textcolor{black!60}{$64.08$} & \textcolor{black!60}{$64.32$} & \textcolor{black!60}{$71.49$} & \textcolor{black!60}{$62.71$} & \textcolor{black!60}{$63.19$} & \textcolor{black!60}{$57.15$}\\
VACE~\citeyearpar{jiang2025vace} & 1.3B & $55.94$ & \underline{\textit{60.98}} & $59.75$ & $60.59$ & $50.91$ & $64.97$\\
\rowcolor{tabstripe}
EdenLive~\citeyearpar{vast2026edenlive} & 5B & \underline{\textit{60.14}} & $56.70$ & \underline{\textit{61.97}} & $\mathbf{62.35}$ & \underline{\textit{55.98}} & $\mathbf{34.29}$\\
\rowcolor{tabours}
\projectbi & 5B & $\mathbf{62.46}$ & $\mathbf{63.10}$ & $\mathbf{67.54}$ & \underline{\textit{61.03}} & $\mathbf{58.81}$ & \underline{\textit{37.23}}\\
\midrule
\rowcolor{tabgroup}
\multicolumn{8}{l}{\textbf{Streaming, causal 4-step}}\\
\rowcolor{black!4}
\textcolor{black!60}{SolarRenderer~\citeyearpar{fang2026solarrenderer}} & \textcolor{black!60}{33B} & \textcolor{black!60}{$64.11$} & \textcolor{black!60}{$64.01$} & \textcolor{black!60}{$71.26$} & \textcolor{black!60}{$62.16$} & \textcolor{black!60}{$62.57$} & \textcolor{black!60}{$78.91$}\\
\rowcolor{black!4}
\textcolor{black!60}{3D-VAE counterpart} & \textcolor{black!60}{5B} & \textcolor{black!60}{$60.38$} & \textcolor{black!60}{$61.32$} & \textcolor{black!60}{$64.08$} & \textcolor{black!60}{$61.56$} & \textcolor{black!60}{$54.66$} & \textcolor{black!60}{$44.50$}\\
EdenLive~\citeyearpar{vast2026edenlive} & 5B & $49.27$ & $47.16$ & $39.68$ & $57.20$ & $41.00$ & $53.27$\\
\rowcolor{tabours}
\project & 5B & $\mathbf{60.38}$ & $\mathbf{60.22}$ & $\mathbf{63.84}$ & $\mathbf{61.05}$ & $\mathbf{54.50}$ & $\mathbf{38.96}$\\
\bottomrule
\end{tabularx}
\end{table}

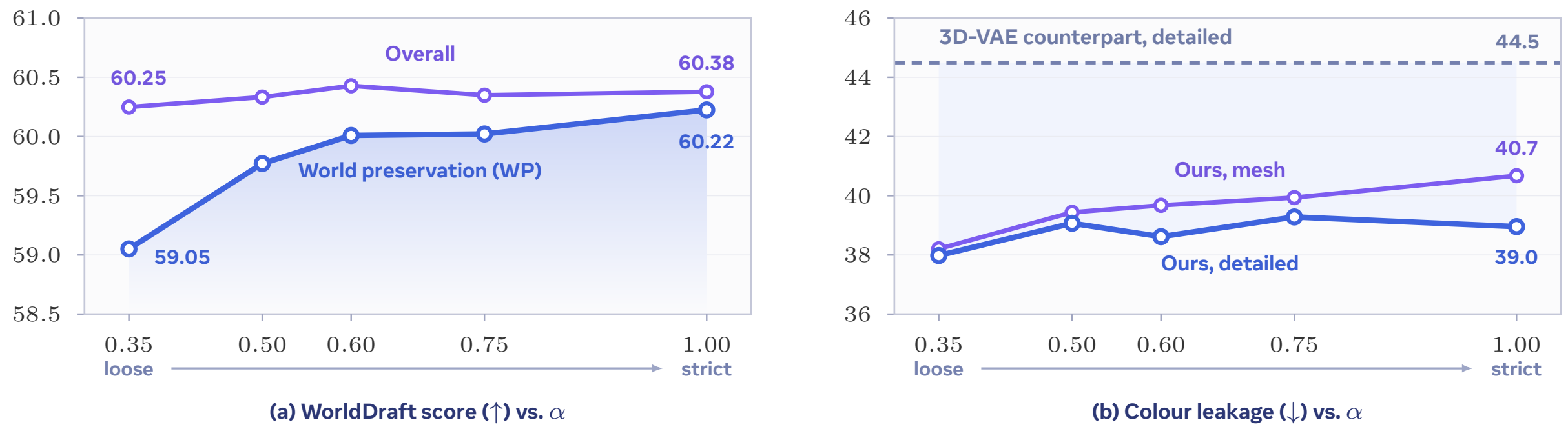
\begin{figure}[t]
  \centering
  \resizebox{\linewidth}{!}{%
  \begin{tikzpicture}[x=1cm,y=1cm,>=Latex,
    tick/.style={font=\fontsize{6.4}{7.2}\selectfont,text=black!80},
    name/.style={font=\sffamily\bfseries\fontsize{6.8}{7.6}\selectfont},
    val/.style={font=\sffamily\bfseries\fontsize{6.4}{7.2}\selectfont},
    cue/.style={font=\sffamily\fontsize{6.4}{7.2}\selectfont,text=vaeSlate}]
    \definecolor{figInk}{HTML}{2B3674}
    \definecolor{oursBlue}{HTML}{3E63DD}
    \definecolor{oursViolet}{HTML}{7C5CF0}
    \definecolor{vaeSlate}{HTML}{7480AE}

    \begin{scope}[shift={(0.90,0)}]
      \fill[figInk!2!white] (0,0.72) rectangle (6.75,3.72);
      \foreach \v/\y in {58.5/0.72, 59.0/1.32, 59.5/1.92, 60.0/2.52, 60.5/3.12, 61.0/3.72} {
        \draw[figInk!10,line width=0.3pt] (0,\y) -- (6.75,\y);
        \draw[figInk!45,line width=0.45pt] (0,\y) -- (-0.07,\y);
        \node[tick,anchor=east] at (-0.11,\y) {$\v$};
      }
      \shade[top color=oursBlue!26!white,bottom color=figInk!2!white]
        (0.45,0.72) -- (0.45,1.381) -- (1.80,2.246) -- (2.70,2.531) -- (4.05,2.546) -- (6.30,2.790) -- (6.30,0.72) -- cycle;
      \draw[oursViolet,line width=1.3pt,line join=round]
        (0.45,2.819) -- (1.80,2.920) -- (2.70,3.034) -- (4.05,2.939) -- (6.30,2.974);
      \draw[oursBlue,line width=1.6pt,line join=round]
        (0.45,1.381) -- (1.80,2.246) -- (2.70,2.531) -- (4.05,2.546) -- (6.30,2.790);
      \foreach \x/\y in {0.45/2.819, 1.80/2.920, 2.70/3.034, 4.05/2.939, 6.30/2.974}
        \filldraw[draw=oursViolet,fill=white,line width=1.0pt] (\x,\y) circle[radius=1.7pt];
      \foreach \x/\y in {0.45/1.381, 1.80/2.246, 2.70/2.531, 4.05/2.546, 6.30/2.790}
        \filldraw[draw=oursBlue,fill=white,line width=1.15pt] (\x,\y) circle[radius=1.9pt];
      \node[name,text=oursViolet!92!black] at (3.40,3.36) {Overall};
      \node[name,text=oursBlue!95!black] at (3.40,2.16) {World preservation (WP)};
      \node[val,text=oursViolet!92!black,anchor=south] at (0.55,2.92) {60.25};
      \node[val,text=oursViolet!92!black,anchor=south] at (6.30,3.07) {60.38};
      \node[val,text=oursBlue!95!black,anchor=west] at (0.58,1.30) {59.05};
      \node[val,text=oursBlue!95!black,anchor=north] at (6.30,2.67) {60.22};
      \draw[figInk!28,line width=0.5pt] (0,0.72) rectangle (6.75,3.72);
      \node[name,font=\sffamily\bfseries\fontsize{7.0}{7.9}\selectfont,text=figInk] at (3.375,-0.28) {(a) WorldDraft score ($\uparrow$) vs.\ $\alpha$};
    \end{scope}

    \begin{scope}[shift={(9.10,0)}]
      \fill[figInk!2!white] (0,0.72) rectangle (6.75,3.72);
      \fill[oursBlue!7!white]
        (0.45,3.270) -- (6.30,3.270) -- (6.30,1.607) -- (4.05,1.705) -- (2.70,1.505) -- (1.80,1.641) -- (0.45,1.314) -- cycle;
      \foreach \v/\y in {36/0.72, 38/1.32, 40/1.92, 42/2.52, 44/3.12, 46/3.72} {
        \draw[figInk!10,line width=0.3pt] (0,\y) -- (6.75,\y);
        \draw[figInk!45,line width=0.45pt] (0,\y) -- (-0.07,\y);
        \node[tick,anchor=east] at (-0.11,\y) {$\v$};
      }
      \draw[vaeSlate,densely dashed,line width=1.1pt] (0,3.270) -- (6.75,3.270);
      \node[name,text=vaeSlate!95!black,anchor=south west] at (0.33,3.29) {3D-VAE counterpart, detailed};
      \node[val,text=vaeSlate!95!black,anchor=south east] at (6.66,3.29) {44.5};
      \draw[oursViolet,line width=1.3pt,line join=round]
        (0.45,1.382) -- (1.80,1.752) -- (2.70,1.823) -- (4.05,1.901) -- (6.30,2.123);
      \draw[oursBlue,line width=1.6pt,line join=round]
        (0.45,1.314) -- (1.80,1.641) -- (2.70,1.505) -- (4.05,1.705) -- (6.30,1.607);
      \foreach \x/\y in {0.45/1.382, 1.80/1.752, 2.70/1.823, 4.05/1.901, 6.30/2.123}
        \filldraw[draw=oursViolet,fill=white,line width=1.0pt] (\x,\y) circle[radius=1.7pt];
      \foreach \x/\y in {0.45/1.314, 1.80/1.641, 2.70/1.505, 4.05/1.705, 6.30/1.607}
        \filldraw[draw=oursBlue,fill=white,line width=1.15pt] (\x,\y) circle[radius=1.9pt];
      \node[name,text=oursViolet!92!black] at (3.40,2.17) {Ours, mesh};
      \node[name,text=oursBlue!95!black] at (3.40,1.22) {Ours, detailed};
      \node[val,text=oursViolet!92!black,anchor=south] at (6.30,2.21) {40.7};
      \node[val,text=oursBlue!95!black,anchor=north] at (6.30,1.50) {39.0};
      \draw[figInk!28,line width=0.5pt] (0,0.72) rectangle (6.75,3.72);
      \node[name,font=\sffamily\bfseries\fontsize{7.0}{7.9}\selectfont,text=figInk] at (3.375,-0.28) {(b) Colour leakage ($\downarrow$) vs.\ $\alpha$};
    \end{scope}

    \foreach \s in {0.90, 9.10} {
      \foreach \a/\x in {0.35/0.45, 0.50/1.80, 0.60/2.70, 0.75/4.05, 1.00/6.30} {
        \draw[figInk!45,line width=0.45pt] (\s+\x,0.72) -- (\s+\x,0.65);
        \node[tick,anchor=north] at (\s+\x,0.61) {$\a$};
      }
      \node[cue,anchor=base] at (\s+0.45,0.10) {loose};
      \node[cue,anchor=base] at (\s+6.30,0.10) {strict};
      \draw[vaeSlate!70,line width=0.6pt,-{Latex[length=3.2pt]}] (\s+0.88,0.17) -- (\s+5.86,0.17);
    }
  \end{tikzpicture}}%
  \caption{\textbf{Test-time adherence sweep of a single four-step model on WorldDraft.}
  (a)~World preservation and Overall. (b)~Colour leakage on detailed and mesh references under conflicting prompts.}
  \label{fig:frontier}
\end{figure}

\noindent\textbf{Adherence Control at Test Time.}
The structure should be followed closely when it is a detailed previsualization,
but only loosely when it is a coarse box. Since our distillation relaxes the
structural latents by a varying amount, the four-step student keeps this choice
open to the user through $\alpha$. As shown in \cref{fig:frontier}, world
preservation on WorldDraft rises from $59.05$ to $60.22$ as $\alpha$ increases on
a single model, while Overall changes by less than $0.2$ points, so that
structure can be loosened or tightened at little cost in quality. Colour leakage
on detailed references stays below that of the 3D-VAE counterpart at every setting,
since the encoder removes colour before the relaxation is applied.

\noindent\textbf{4K Refinement and Decoder Transfer.}
Hidden-state decoding also extends beyond 720p and beyond our own backbone.
After streaming, an offline FlashVSR-v1.1 Tiny
refiner~\citep{zhuang2026flashvsr} can upsample our videos to 4K, where its
native decoder again accounts for a large share of the cost. We replace this
decoder with a hidden-state decoder of about a tenth of its size, which decodes
faster at slightly lower no-reference quality scores. As shown in
\cref{fig:qual-4k}, it recovers fine detail that bicubic upsampling leaves
blurred. The 720p decoder can likewise be adapted to a frozen EdenLive backbone.

\begin{figure}[t]
  \centering
  \includegraphics[width=\linewidth]{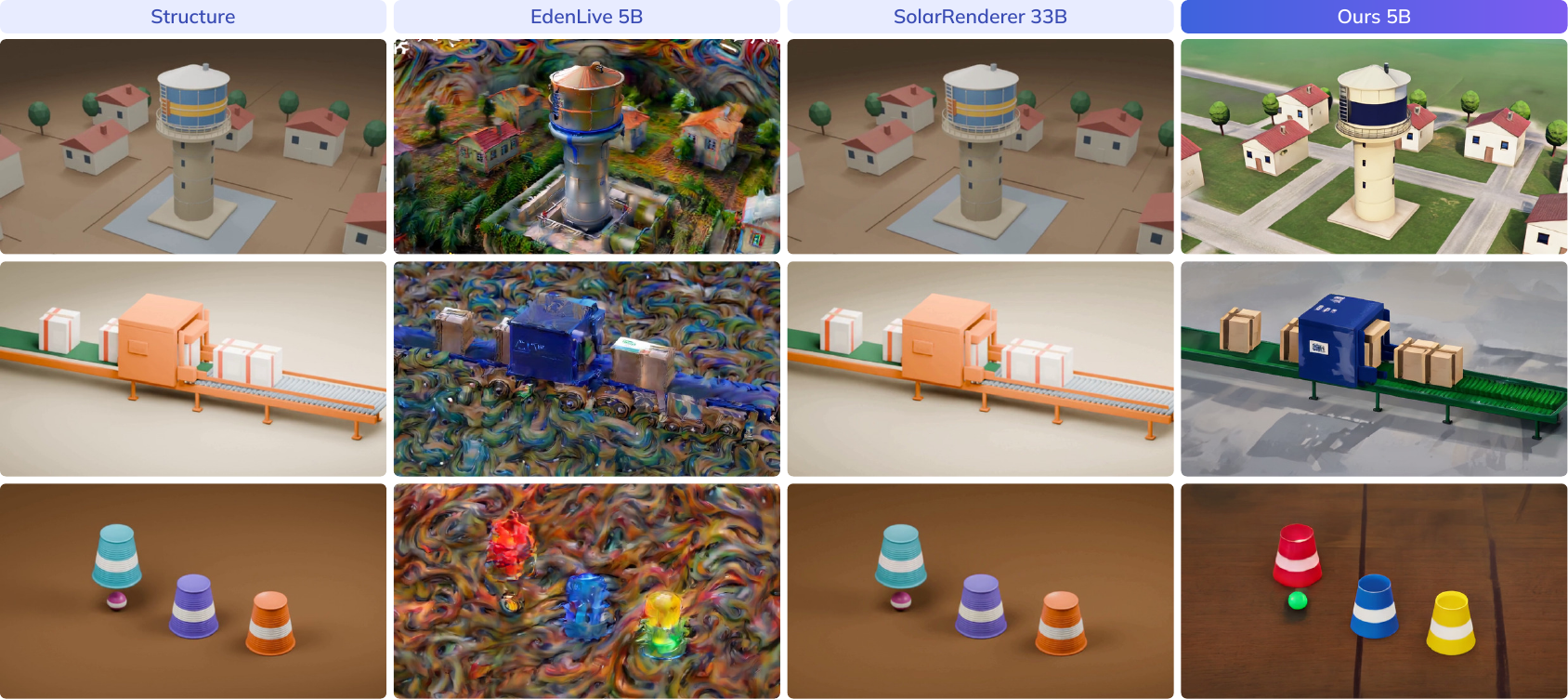}
  \caption{\textbf{Qualitative comparison under appearance conflict on WorldDraft using structure and text only.}
  5B EdenLive degrades into noisy textures and 33B SolarRenderer largely copies the reference colours, whereas 5B \project renders the prompted green village, blue packing machine, and scarlet, cobalt, and yellow cups.}
  \label{fig:qual-appearance}
\end{figure}

\begin{table}[t]
\centering
\caption{\textbf{Comparison on PROWBench for interactive and long-horizon rendering.}
Official scores across five interactive subsets; Multi-View averages the eight scenes valid for all methods. There, EdenLive starts from per-camera first frames under the official protocol. Given the same first frames, ours reaches $82.13$.}
\label{tab:prowbench}
\tablefont
\setlength{\tabcolsep}{2.5pt}
\renewcommand{\arraystretch}{1.13}
\begin{tabularx}{\linewidth}{l c *{5}{>{\centering\arraybackslash}X}}
\toprule
\rowcolor{tabhead}
\resulthead{Method} & \resulthead{Size} & \resulthead{Long-Horizon$\uparrow$} & \resulthead{Verified-FF$\uparrow$} & \resulthead{Gunfight$\uparrow$} & \resulthead{Multi-View$\uparrow$} & \resulthead{Unverified-FF$\uparrow$}\\
\midrule
\rowcolor{tabgroup}
\multicolumn{7}{l}{\textbf{Official leaderboard}}\\
LynnReal-Omni 1.0~\citeyearpar{mao2026lynnrealomninativemultimodalvideo} & 32B & \underline{\textit{52.24}} & $\mathbf{68.91}$ & $\mathbf{66.68}$ & \underline{\textit{80.73}} & $\mathbf{69.57}$\\
\rowcolor{tabstripe}
MiniMax-H3~\citeyearpar{minimax2026h3} & 33B & $51.94$ & \underline{\textit{68.00}} & \underline{\textit{64.76}} & $\mathbf{83.28}$ & \underline{\textit{67.57}}\\
CWM~\citeyearpar{chen2026cwm} & -- & $\mathbf{52.50}$ & $67.02$ & $64.07$ & $80.70$ & $65.61$\\
\rowcolor{tabstripe}
C2R~\citeyearpar{gomeznogales2026coarsetoreal} & 14B & $44.46$ & $62.82$ & $60.36$ & $64.39$ & $60.71$\\
\midrule
\rowcolor{tabgroup}
\multicolumn{7}{l}{\textbf{Offline renderers}}\\
\rowcolor{black!4}
\textcolor{black!60}{SolarRenderer~\citeyearpar{fang2026solarrenderer}} & \textcolor{black!60}{33B} & \textcolor{black!60}{$62.02$} & \textcolor{black!60}{$68.19$} & \textcolor{black!60}{$65.31$} & \textcolor{black!60}{$76.46$} & \textcolor{black!60}{$68.57$}\\
VACE~\citeyearpar{jiang2025vace} & 1.3B & \underline{\textit{59.59}} & $\mathbf{68.83}$ & $61.80$ & \underline{\textit{69.33}} & \underline{\textit{66.71}}\\
\rowcolor{tabstripe}
EdenLive~\citeyearpar{vast2026edenlive} & 5B & $54.03$ & $67.54$ & \underline{\textit{65.53}} & $64.26$ & $63.42$\\
\rowcolor{tabours}
\projectbi & 5B & $\mathbf{59.82}$ & \underline{\textit{68.24}} & $\mathbf{65.84}$ & $\mathbf{72.53}$ & $\mathbf{67.07}$\\
\midrule
\rowcolor{tabgroup}
\multicolumn{7}{l}{\textbf{Streaming, causal 4-step}}\\
\rowcolor{black!4}
\textcolor{black!60}{SolarRenderer~\citeyearpar{fang2026solarrenderer}} & \textcolor{black!60}{33B} & \textcolor{black!60}{$58.42$} & \textcolor{black!60}{$68.05$} & \textcolor{black!60}{$64.59$} & \textcolor{black!60}{$75.22$} & \textcolor{black!60}{$67.92$}\\
\rowcolor{black!4}
\textcolor{black!60}{3D-VAE counterpart} & \textcolor{black!60}{5B} & \textcolor{black!60}{$58.73$} & \textcolor{black!60}{$68.33$} & \textcolor{black!60}{$65.31$} & \textcolor{black!60}{$74.42$} & \textcolor{black!60}{$67.52$}\\
EdenLive~\citeyearpar{vast2026edenlive} & 5B & $48.64$ & $67.32$ & $64.78$ & $\mathbf{77.72}$ & $63.89$\\
\rowcolor{tabours}
\project & 5B & $\mathbf{58.56}$ & $\mathbf{67.59}$ & $\mathbf{65.20}$ & $73.75$ & $\mathbf{67.63}$\\
\bottomrule
\end{tabularx}
\end{table}

\subsection{Comparative Study}
\label{sec:main-results}

\noindent\textbf{General Rendering and Appearance Conflict.}
Our model follows the prompt when it disagrees with the colours of the
reference, and it leads 5B streaming rendering on WorldDraft. In
\cref{tab:worlddraft}, it reaches $60.38$ Overall against $49.27$ for streaming
EdenLive and is ahead on every sub-score. With four causal steps, it also
exceeds the $50$-step VACE and several leaderboard models of 8.3B to 14B. The
33B streaming SolarRenderer scores higher Overall, but its colour leakage is
$78.91$ against $38.96$ for ours. Our encoder never sees a stable
association between colour and content during training, so it passes on geometry
and leaves appearance to the prompt. \Cref{fig:qual-appearance} shows the same
behaviour, where SolarRenderer reproduces the reference palette and ours renders
the prompted colours.

\begin{figure}[t]
  \centering
  \includegraphics[width=\linewidth]{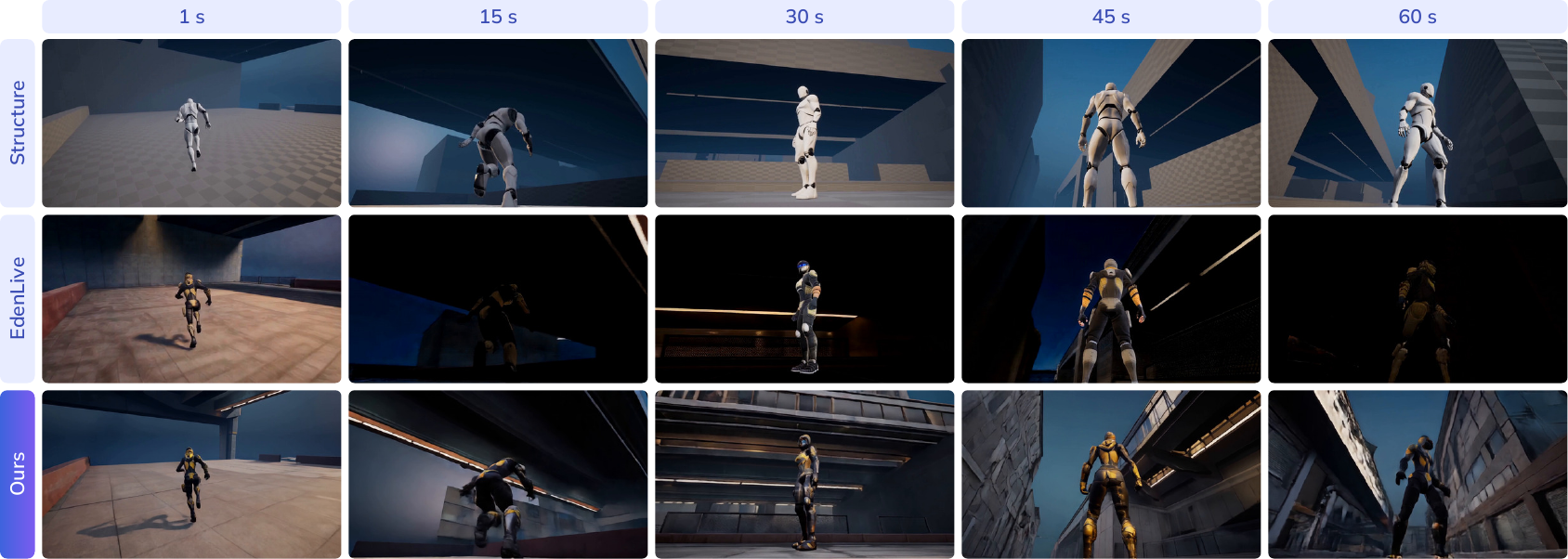}
  \caption{\textbf{Qualitative 60-second streaming rollout from the same first frame.}
  5B EdenLive darkens from $15$\,s onward, whereas 5B \project maintains scene structure, lighting, and character continuity through $60$\,s.}
  \label{fig:qual-long}
\end{figure}

\begin{table}[t]
\centering
\caption{\textbf{Comparison on our body-shape conflict suite for geometry-conflict control.}
Evaluated on $256$ clips where reference proportions conflict with the character image.}
\label{tab:conflict}
\tablefont
\setlength{\tabcolsep}{3.0pt}
\renewcommand{\arraystretch}{1.14}
\begin{tabularx}{\linewidth}{l c *{4}{>{\centering\arraybackslash}X}}
\toprule
\rowcolor{tabhead}
\resulthead{Method} & \resulthead{Size} & \resulthead{Head-Body\\Err.$\downarrow$} & \resulthead{Identity\\Sim.$\uparrow$} & \resulthead{Person\\Det.$\uparrow$} & \resulthead{Limb\\Corr.$\uparrow$}\\
\midrule
\rowcolor{tabgroup}
\multicolumn{6}{l}{\textbf{Offline renderers}}\\
\rowcolor{black!4}
\textcolor{black!60}{SolarRenderer~\citeyearpar{fang2026solarrenderer}} & \textcolor{black!60}{33B} & \textcolor{black!60}{$0.0586$} & \textcolor{black!60}{$0.8691$} & \textcolor{black!60}{$0.9612$} & \textcolor{black!60}{$0.8517$}\\
VACE~\citeyearpar{jiang2025vace} & 1.3B & -- & -- & $0.0768$ & --\\
\rowcolor{tabstripe}
EdenLive~\citeyearpar{vast2026edenlive} & 5B & \underline{\textit{0.0766}} & $\mathbf{0.8954}$ & \underline{\textit{0.9637}} & \underline{\textit{0.5902}}\\
\rowcolor{tabours}
\projectbi & 5B & $\mathbf{0.0555}$ & \underline{\textit{0.8950}} & $\mathbf{0.9666}$ & $\mathbf{0.7291}$\\
\midrule
\rowcolor{tabgroup}
\multicolumn{6}{l}{\textbf{Streaming, causal 4-step}}\\
\rowcolor{black!4}
\textcolor{black!60}{SolarRenderer~\citeyearpar{fang2026solarrenderer}} & \textcolor{black!60}{33B} & \textcolor{black!60}{$0.0945$} & \textcolor{black!60}{$0.8142$} & \textcolor{black!60}{$0.9396$} & \textcolor{black!60}{$0.7342$}\\
\rowcolor{black!4}
\textcolor{black!60}{3D-VAE counterpart} & \textcolor{black!60}{5B} & \textcolor{black!60}{$0.0764$} & \textcolor{black!60}{$0.8845$} & \textcolor{black!60}{$0.9539$} & \textcolor{black!60}{$0.7348$}\\
EdenLive~\citeyearpar{vast2026edenlive} & 5B & $0.1861$ & $0.8171$ & $0.8915$ & $0.5370$\\
\rowcolor{tabours}
\project & 5B & $\mathbf{0.0733}$ & $\mathbf{0.8809}$ & $\mathbf{0.9558}$ & $\mathbf{0.7248}$\\
\bottomrule
\end{tabularx}
\end{table}

\noindent\textbf{Interactive and Long-Horizon Rendering.}
Our model remains stable over long rollouts, where errors accumulate from chunk
to chunk. On the $30$-second Long-Horizon subset of \cref{tab:prowbench}, it
reaches $58.56$ against $48.64$ for streaming EdenLive and also exceeds the best
leaderboard score of $52.50$. EdenLive is ahead only on Multi-View, where it
starts from per-camera first frames of MiniMax-H3~\citep{minimax2026h3}, and
ours overtakes it once both receive the same first frames. Across the five
subsets, our 5B model performs on par with the 33B streaming SolarRenderer and
with its own 3D-VAE counterpart, which indicates that removing the 3D VAE does
not harm temporal stability. In the $60$-second rollout of
\cref{fig:qual-long}, scene structure and lighting are preserved until the end,
whereas EdenLive gradually darkens.

\begin{figure}[t]
  \centering
  \includegraphics[width=\linewidth]{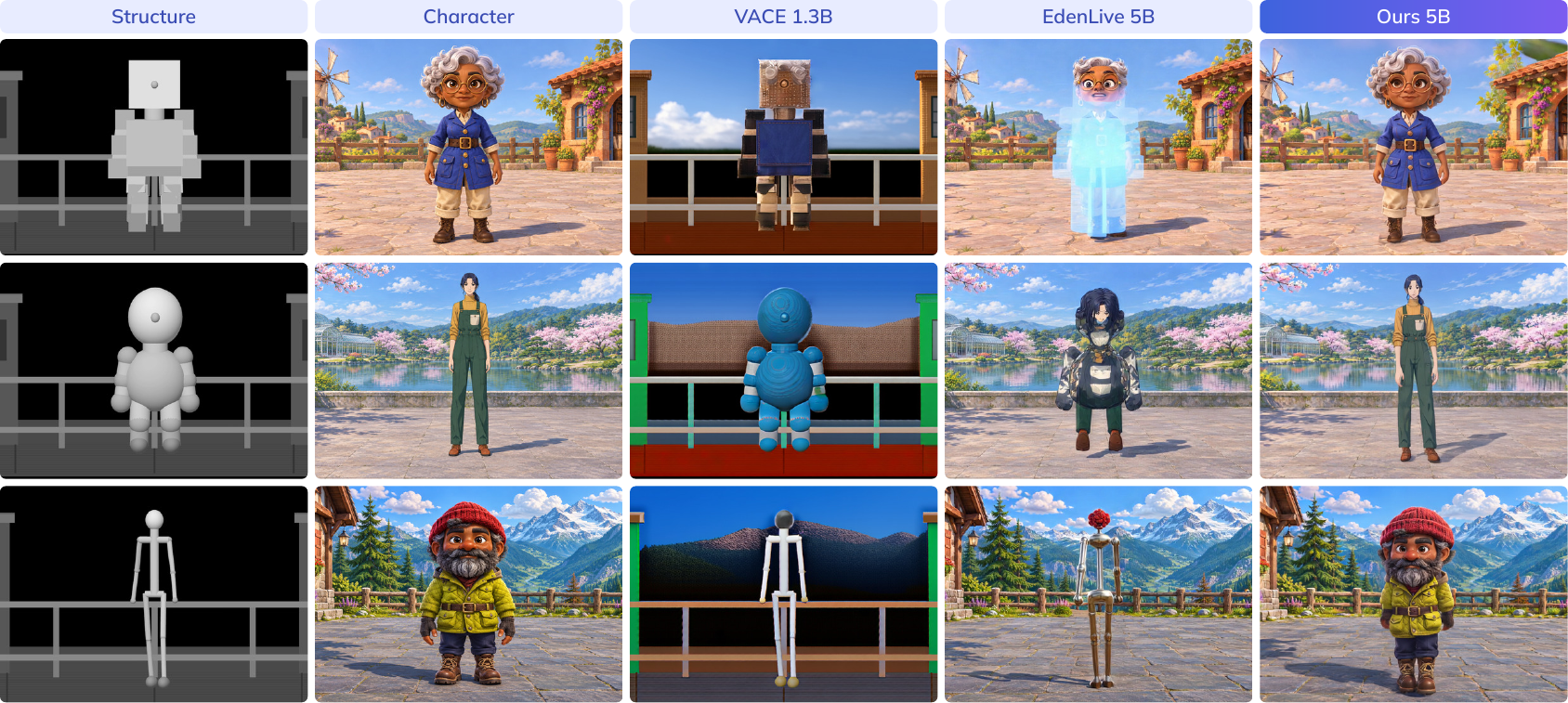}
  \caption{\textbf{Qualitative comparison under geometry conflict across coarse box, sphere, and stick-figure references.}
  VACE 1.3B retains the proxy shapes and 5B EdenLive blends them into the body, whereas 5B \project preserves character identity and natural anatomy.}
  \label{fig:qual-geometry}
\end{figure}

\noindent\textbf{Geometry Conflict.}
Our model keeps the anatomy of a character even when the structural reference
suggests different proportions. In \cref{tab:conflict}, it lowers the
head-to-body ratio error to $0.0733$ from $0.1861$ for streaming EdenLive and
leads it on all four metrics. The error is also lower than that of the 33B
streaming SolarRenderer. The 3D-VAE counterpart, trained on the same relaxed and
coarsened references, reaches a similar $0.0764$, which suggests that this
robustness comes mainly from training. From loose references, the model learns
to read a box or a sphere as a cue for pose and position, and takes the
body shape from the character image. As shown in \cref{fig:qual-geometry}, VACE
and EdenLive instead inherit the proxy shape.

\begin{table}[t]
\centering
\caption{\textbf{Step-by-step removal of the 3D VAE.}
Each row changes one component of the row above.}
\label{tab:ablations}
\tablefont
\setlength{\tabcolsep}{2.4pt}
\renewcommand{\arraystretch}{1.14}
\begin{tabularx}{\linewidth}{l c l *{6}{>{\centering\arraybackslash}X}}
\toprule
\rowcolor{tabhead}
\resulthead{Encoder} & \resulthead{Colour aug.} & \resulthead{Decoder} & \resulthead{SL$_{P_2}$$\downarrow$} & \resulthead{FPS$\uparrow$} & \resulthead{Peak Mem.\\(GiB)$\downarrow$} & \resulthead{Overall$\uparrow$} & \resulthead{Long-Hor.$\uparrow$} & \resulthead{Ver.-FF$\uparrow$}\\
\midrule
3D VAE & -- & 3D VAE & $44.50$ & $2.79$ & $39.27$ & $60.38$ & $58.73$ & $68.33$\\
\rowcolor{tabstripe}
\textbf{Ours} & -- & 3D VAE & $40.94$ & $3.06$ & $38.07$ & $59.81$ & $59.35$ & $67.81$\\
\textbf{Ours} & $\checkmark$ & 3D VAE & $38.70$ & $3.06$ & $38.07$ & $60.54$ & $58.96$ & $68.15$\\
\rowcolor{tabours}
\textbf{Ours} & $\checkmark$ & \textbf{Ours} & $38.96$ & $5.83$ & $21.34$ & $60.38$ & $58.56$ & $67.59$\\
\bottomrule
\end{tabularx}
\end{table}

\subsection{Ablation Study}
\label{sec:ablations}

\noindent\textbf{Two-Sided VAE Removal.}
To separate the gains at the two ends, we start from the 3D-VAE counterpart and
replace one component at a time in \cref{tab:ablations}. The encoder is
responsible for controllability. It lowers colour leakage from $44.50$ to
$40.94$ even without colour augmentation, and to $38.70$ with it, so the benefit
comes from both the encoder and the way it is trained. The decoder is
responsible for efficiency. It raises the speed from $3.06$ to $5.83$\,FPS and
accounts for most of the memory saving. All quality scores stay within one point
along the way, which shows that the two replacements are complementary.

\begin{table}[!t]
\centering
\caption{\textbf{Ablation on the streaming pixel decoder.}
Seam32 is the signed discontinuity at $32$-pixel block borders.}
\label{tab:decoder}
\tablefont
\setlength{\tabcolsep}{2.4pt}
\renewcommand{\arraystretch}{1.14}
\begin{tabularx}{\linewidth}{l c *{5}{>{\centering\arraybackslash}X}}
\toprule
\rowcolor{tabhead}
\resulthead{Decoder variant} & \resulthead{Params} & \resulthead{Decode\\(ms)$\downarrow$} & \resulthead{PSNR$\uparrow$} & \resulthead{LPIPS$\downarrow$} & \resulthead{$E_\text{warp}$$\downarrow$} & \resulthead{Seam32\\($\to 0$)}\\
\midrule
\rowcolor{tabours}
\textbf{Ours} & $26.7\text{M}$ & $75.1$ & $27.82$ & $0.1545$ & $8.28$ & $-0.40$\\
\midrule
\rowcolor{tabgroup}
\multicolumn{7}{l}{\textbf{Decoder architecture}}\\
\quad w/ FastFrames-style head~\citeyearpar{fastframes2026} & $80.4\text{M}$ & $48.4$ & $27.43$ & $0.2366$ & $8.23$ & $+45.68$\\
\rowcolor{tabstripe}
\quad w/ DWD-style head~\citeyearpar{dwd2026} & $52.7\text{M}$ & $84.8$ & $26.82$ & $0.2569$ & $10.11$ & $+11.34$\\
\midrule
\rowcolor{tabgroup}
\multicolumn{7}{l}{\textbf{Temporal fusion}}\\
\quad w/o temporal fusion & $26.7\text{M}$ & $75.1$ & $27.08$ & $0.1689$ & $17.02$ & $-0.24$\\
\rowcolor{tabstripe}
\quad w/o motion flow & $26.7\text{M}$ & $75.1$ & $27.69$ & $0.1572$ & $8.78$ & $-0.41$\\
\quad w/o cross-latent cache & $26.7\text{M}$ & $75.1$ & $27.35$ & $0.1634$ & $11.92$ & $-0.22$\\
\bottomrule
\end{tabularx}
\end{table}

\noindent\textbf{Decoder Architecture.}
To examine how hidden states should be decoded, we replace our decoder with two
direct-pixel designs in \cref{tab:decoder}. The FastFrames-style head decodes
every token independently on the frozen backbone, and the DWD-style head
finetunes the last eight blocks and adds a framewise refiner. The first leaves a
seam score of $+45.68$ and the second $+11.34$, compared with $-0.40$ for ours.
Since neighbouring tokens share no context before they become pixels, each block
is reconstructed on its own and its borders do not match. Our 2D convolutions
exchange features across tokens before upsampling, which removes the seams with
far fewer parameters than the per-token head and keeps the backbone frozen. The
slightly lower flow-warping error of the per-token head does not reflect these
seams.

\noindent\textbf{Temporal Fusion.}
To verify how a 2D decoder obtains smooth motion, we disable parts of the
temporal fusion module at inference in the bottom block of \cref{tab:decoder}.
Without the module, the flow-warping error doubles from $8.28$ to $17.02$ and
PSNR drops as well, since each frame is then decoded without knowledge of the
previous one. Clearing the cache at latent boundaries recovers only part of the
gap, with an error of $11.92$, which shows that flicker concentrates where one
latent ends and the next begins. Removing the motion flow has a smaller effect,
because the cached feature is still available but is no longer aligned with the
current frame. Smooth video thus relies mainly on carrying features across
latents.

\section{Conclusion}
\label{sec:conclusion}

We presented \project, a 5B streaming renderer that turns structural references
into photorealistic video with \key{no VAE at inference}. On the input side,
VAE-Free In-Context Structure Conditioning encodes geometry without reference
colours, computes structural tokens once per chunk, and keeps adherence strength
adjustable after distillation. On the output side, the Feature-Coupled Streaming
Decoder reads the hidden states of a frozen backbone and produces sharp, smooth
720p video without 3D convolutions. It doubles single-GPU speed
at nearly half the memory, streams in \textit{real time} on two
\deploygpus, and leads same-scale streaming baselines in general rendering, long
rollouts, and geometry conflict.

\clearpage
\reportappendix
\section{Implementation and Evaluation Details}
\label{app:implementation}
\suppressfloats[t]

\noindent\textbf{Structure Encoder and Attention Mask.}
To decouple geometry from reference colours, training rotates the BT.601 colour
channels $(\mathrm{Cb},\mathrm{Cr})$ of $85\%$ of clips by $Q_\theta\in\mathrm{SO}(2)$
at fixed luminance $Y$:
\begin{equation}
  \begin{bmatrix}\mathrm{Cb}'\\\mathrm{Cr}'\end{bmatrix}
  =
  \begin{bmatrix}\cos\theta & -\sin\theta\\\sin\theta & \cos\theta\end{bmatrix}
  \begin{bmatrix}\mathrm{Cb}\\\mathrm{Cr}\end{bmatrix},
  \qquad \theta\sim\mathcal{U}(-\pi,\pi).
  \label{eq:o2-invariance}
\end{equation}
Because greyscale inputs such as depth maps satisfy $\mathrm{Cb}=\mathrm{Cr}=0$,
they remain unchanged under $Q_\theta$, whereas coloured references vary freely
in hue. The rotated frames are encoded by a $5.47$M causal network consisting of
a $4\times4$ pixel-unshuffle stem and two spatiotemporal downsampling blocks
with channel widths $64$, $128$, and $256$, matching the latent grid of
Wan2.2-TI2V-5B. Inside the backbone, we enforce one-pass structural caching by restricting each
$3$-latent structural chunk to attend only to $R$ and itself, while the target
chunk attends to $R$, its aligned structural chunk, and the $3+9$ clean cache.

\noindent\textbf{Training and Deployment Settings.}
Stages~1 and~2 train on a $55{:}30{:}15$ mix of dense, sparse, and
structure-free clips so the backbone retains general video quality alongside
structural control. Both stages align block-$12$ target features to frozen
DINOv3 and sample $\alpha\in[0.25,1]$ on dense references and $[0.35,1]$ on
sparse ones. Stage~3 then initializes four-step denoising with rank-$256$ LoRA,
after which Stage~4 performs causal distribution matching at a $5{:}1$
critic-to-student update ratio using $w_c=3.0$ and $w_s=0.5$. To support both
video continuation and external style references, $70\%$ of Stage-4 rollouts
condition on the exact first frame and $30\%$ on an external appearance image.
Once the four-step backbone is frozen, our $26.7$M decoder is supervised against
same-trajectory Wan 3D-VAE outputs $D(\hat z_0)$ using pixel $L_1$ plus $0.045$
VGG LPIPS~\citep{zhang2018lpips}. For real-time two-GPU streaming at $25.65$\,FPS, the same weights run in FP8
with SageAttention using a $4/3$-step schedule and a $4+3$ cache.

\noindent\textbf{Direct-Pixel Baselines.}
For the comparison in \cref{tab:decoder}, the FastFrames-style
head~\citep{fastframes2026} applies three causal depthwise-convolution blocks
and maps each token to its own $4\times32\times32\times3$ pixel block. The
DWD-style head~\citep{dwd2026} finetunes a linear Oklab head jointly with the
last eight DiT blocks, followed by a $5.48$M framewise RGB refiner.

\noindent\textbf{Evaluation Protocols.}
All main benchmark scores average three runs. WorldDraft~\citep{worlddraft2026}
consists of $432$ five-second cases across $48$ scene families combining coarse
boxes, simulation meshes, and detailed previsualizations under neutral, aligned,
and conflicting prompts. PROWBench~\citep{prowbench2026} evaluates $10$
no-first-frame $30$-second Long-Horizon episodes, $40$ Verified-FF clips, $20$
Gunfight clips, $10$ four-view Multi-View scenes rendered independently per view,
and $90$ Unverified-FF clips. Since geometric consistency requires overlapping
views, \cref{tab:prowbench} averages the eight Multi-View scenes valid for all
methods. Under the official image-seeded protocol where streaming EdenLive
starts Multi-View from per-camera MiniMax-H3 first frames, starting our model
from the same frames lifts its Multi-View score to $82.13$ against $77.72$ for
EdenLive. Finally, our body-shape conflict suite pairs $8$ characters with $32$
structural clips into $256$ neutral-prompt clips of $121$ frames, scored every
fourth frame for head-to-body ratio error, identity similarity, single-person
detection, and limb-motion correlation. Because VACE 1.3B detects a single
person on only $7.7\%$ of frames, its remaining three metrics are omitted in
\cref{tab:conflict}.

\begin{table}[b]
\centering
\caption{\textbf{Extended comparison with lightweight latent decoders.}
Evaluated on the $52$ four-step causal trajectories of \cref{fig:vae-tradeoff,tab:decoder}. Best among lightweight decoders in bold.}
\label{tab:app-decoder}
\tablefont
\setlength{\tabcolsep}{2.8pt}
\renewcommand{\arraystretch}{1.14}
\begin{tabularx}{\linewidth}{l c *{6}{>{\centering\arraybackslash}X}}
\toprule
\rowcolor{tabhead}
\resulthead{Decoder} & \resulthead{Params} & \resulthead{Decode\\(ms)$\downarrow$} & \resulthead{PSNR$\uparrow$} & \resulthead{LPIPS$\downarrow$} & \resulthead{Seam32\\($\to 0$)} & \resulthead{$E_\text{warp}$$\downarrow$} & \resulthead{MUSIQ$\uparrow$}\\
\midrule
\rowcolor{black!4}
\textcolor{black!60}{Wan 3D VAE~\citeyearpar{wan2025wan}} & \textcolor{black!60}{$555\text{M}$} & \textcolor{black!60}{$1932.2$} & \textcolor{black!60}{$27.75$} & \textcolor{black!60}{$0.1390$} & \textcolor{black!60}{$+0.60$} & \textcolor{black!60}{$8.64$} & \textcolor{black!60}{$72.06$}\\
\midrule
TAEW2.2~\citeyearpar{boerbohan2025taehv} & $\mathbf{9.92\text{M}}$ & $13.5$ & $27.19$ & $0.1687$ & $+1.64$ & $10.30$ & $\mathbf{71.58}$\\
\rowcolor{tabstripe}
LightTAE v2~\citeyearpar{lightx2v2025} & $\mathbf{9.92\text{M}}$ & $\mathbf{13.4}$ & $27.55$ & $0.1892$ & $+0.62$ & $8.35$ & $65.78$\\
TAEW2.2-Super~\citeyearpar{boerbohan2025taehv} & $19.0\text{M}$ & $31.8$ & $27.60$ & $0.1585$ & $+1.17$ & $10.12$ & $71.42$\\
\rowcolor{tabours}
\project \textbf{decoder} & $26.7\text{M}$ & $75.1$ & $\mathbf{27.82}$ & $\mathbf{0.1545}$ & $\mathbf{-0.40}$ & $\mathbf{8.28}$ & $70.67$\\
\bottomrule
\end{tabularx}
\end{table}

\section{Additional Studies}
\label{app:studies}

\begin{table}[t]
\centering
\caption{\textbf{Decoder transfer to frozen EdenLive.}
Fidelity to EdenLive's own 3D-VAE decoding of identical four-step trajectories across $60$ first-frame PROWBench clips. Best in bold.}
\label{tab:app-transfer}
\tablefont
\setlength{\tabcolsep}{2.4pt}
\renewcommand{\arraystretch}{1.14}
\begin{tabularx}{\linewidth}{l c c *{6}{>{\centering\arraybackslash}X}}
\toprule
\rowcolor{tabhead}
 & & & \multicolumn{2}{c}{\textit{Verified-FF}} & \multicolumn{2}{c}{\textit{Gunfight}} & \multicolumn{2}{c}{\textit{All clips}}\\
\rowcolor{tabhead}
\resulthead{Decoder} & \resulthead{Params} & \resulthead{Input} & \resulthead{PSNR$\uparrow$} & \resulthead{LPIPS$\downarrow$} & \resulthead{PSNR$\uparrow$} & \resulthead{LPIPS$\downarrow$} & \resulthead{PSNR$\uparrow$} & \resulthead{LPIPS$\downarrow$}\\
\midrule
\rowcolor{tabgroup}
\multicolumn{9}{l}{\textbf{Latent decoders}}\\
LightTAE~\citeyearpar{lightx2v2025} & $9.92\text{M}$ & latent & $32.91$ & $0.1925$ & $35.23$ & $0.1571$ & $33.68$ & $0.1807$\\
\rowcolor{tabstripe}
TAEW2.2~\citeyearpar{boerbohan2025taehv} & $9.92\text{M}$ & latent & $34.05$ & $0.1118$ & $36.44$ & $0.0893$ & $34.85$ & $0.1043$\\
TAEW2.2-Super~\citeyearpar{boerbohan2025taehv} & $19.0\text{M}$ & latent & $37.35$ & $0.0736$ & $38.88$ & $0.0676$ & $37.86$ & $0.0716$\\
\midrule
\rowcolor{tabgroup}
\multicolumn{9}{l}{\textbf{Hidden-state decoder (ours)}}\\
Before adaptation & $26.7\text{M}$ & hidden & $22.72$ & $0.2520$ & $22.40$ & $0.2480$ & $22.61$ & $0.2506$\\
\rowcolor{tabours}
Adapted, $2{,}000$ steps & $26.7\text{M}$ & hidden & $36.46$ & $0.0822$ & $37.87$ & $0.0664$ & $36.93$ & $0.0769$\\
\rowcolor{tabours}
Adapted, $18{,}000$ steps & $26.7\text{M}$ & hidden & $37.28$ & $0.0728$ & $38.73$ & $0.0577$ & $37.76$ & $0.0678$\\
\rowcolor{tabours}
Adapted, $18{,}000$ steps & $26.8\text{M}$ & hidden + latent & $\mathbf{37.53}$ & $\mathbf{0.0710}$ & $\mathbf{39.13}$ & $\mathbf{0.0555}$ & $\mathbf{38.06}$ & $\mathbf{0.0658}$\\
\bottomrule
\end{tabularx}
\end{table}

\begin{table}[t]
\centering
\caption{\textbf{Offline 4K refinement metrics at $3840\times2112$.}
Evaluated on identical 720p \project outputs across $208$ SolarBench clips~\citep{fang2026solarrenderer}, replacing the $45.34$M TCDecoder of FlashVSR-v1.1 Tiny~\citep{zhuang2026flashvsr} with our $4.71$M hidden-state decoder. Best refiner decoder in bold.}
\label{tab:app-4k}
\tablefont
\setlength{\tabcolsep}{3.2pt}
\renewcommand{\arraystretch}{1.14}
\begin{tabularx}{\linewidth}{l c *{4}{>{\centering\arraybackslash}X}}
\toprule
\rowcolor{tabhead}
\resulthead{4K output decoder} & \resulthead{Params} & \resulthead{Decode\\(ms/frame)$\downarrow$} & \resulthead{MUSIQ$\uparrow$} & \resulthead{DOVER\\tech.$\uparrow$} & \resulthead{Motion\\err.$\downarrow$}\\
\midrule
\rowcolor{black!4}
\textcolor{black!60}{Bicubic upsampling ($720\text{p}\!\to\!4\text{K}$)} & \textcolor{black!60}{$0$} & \textcolor{black!60}{$0.9$} & \textcolor{black!60}{$25.69$} & \textcolor{black!60}{$5.17$} & \textcolor{black!60}{$0.3301$}\\
\midrule
FlashVSR-v1.1 Tiny + native TCDecoder~\citeyearpar{zhuang2026flashvsr} & $45.34\text{M}$ & $180.2$ & $\mathbf{49.28}$ & $\mathbf{10.49}$ & $0.4581$\\
\rowcolor{tabours}
\textbf{FlashVSR-v1.1 Tiny + hidden-state decoder} & $\mathbf{4.71\text{M}}$ & $\mathbf{124.3}$ & $48.33$ & $10.25$ & $\mathbf{0.4350}$\\
\bottomrule
\end{tabularx}
\end{table}

\noindent\textbf{Comparison with Community Lightweight Decoders.}
Among lightweight decoders, our hidden-state design achieves the highest
reconstruction fidelity. \Cref{tab:app-decoder} compares it against community
tiny latent decoders~\citep{boerbohan2025taehv,lightx2v2025} and adds
no-reference MUSIQ~\citep{ke2021musiq}. Our $26.7$M decoder leads the
lightweight group on PSNR, LPIPS, block seams, and flow-warping error, reaching
$27.82$\,dB PSNR and $8.28$ $E_{\text{warp}}$, whereas TAEW2.2 and TAEW2.2-Super
run faster and score slightly higher on MUSIQ. Wan 3D VAE keeps the lowest LPIPS at $0.1390$, reflecting slightly sharper fine
contours.

\noindent\textbf{Decoder Transfer to Frozen EdenLive.}
Hidden-state decoding also transfers to backbones we did not train. Freezing
causal four-step 5B EdenLive and adapting our pretrained decoder to its
final-step hidden states against EdenLive's 3D-VAE outputs in
\cref{tab:app-transfer} lifts PSNR from $22.61$ to $36.93$\,dB within $2{,}000$
steps, already ahead of EdenLive's default LightTAE at $33.68$\,dB. Training to
$18{,}000$ steps reaches $37.76$\,dB with lower LPIPS than every latent decoder,
and concatenating the final latent further reaches $38.06$\,dB PSNR and $0.0658$
LPIPS, surpassing TAEW2.2-Super.

\noindent\textbf{Offline 4K Refinement.}
Hidden-state decoding also accelerates offline 4K refinement after 720p
streaming. In \cref{tab:app-4k}, replacing the $45.34$M native TCDecoder of
FlashVSR-v1.1 Tiny with our $4.71$M hidden-state decoder on $208$ SolarBench
clips reduces per-frame decoding time from $180.2$ to $124.3$\,ms and lowers
motion error from $0.4581$ to $0.4350$, while staying close to the native
decoder on MUSIQ and DOVER.

\newpage
\begin{table}[t]
\centering
\caption{\textbf{Comparison of structure encoders on WorldDraft.}
Evaluated on the $24$-step Stage-1 model under identical Wan 3D-VAE decoding, reporting single-GPU BF16 chunk encoding time and WorldDraft scores. Best in bold.}
\label{tab:app-encoder}
\tablefont
\setlength{\tabcolsep}{2.2pt}
\renewcommand{\arraystretch}{1.14}
\begin{tabularx}{\linewidth}{l c c *{6}{>{\centering\arraybackslash}X}}
\toprule
\rowcolor{tabhead}
\resulthead{Stage-1 encoder} & \resulthead{Params} & \resulthead{Encode\\(ms)$\downarrow$} & \resulthead{Overall$\uparrow$} & \resulthead{WP$\uparrow$} & \resulthead{RF$\uparrow$} & \resulthead{VQ$\uparrow$} & \resulthead{AP$\uparrow$} & \resulthead{SL$_{P_2}$$\downarrow$}\\
\midrule
Wan 3D-VAE encoder~\citeyearpar{wan2025wan} & $149.6\text{M}$ & $404.9$ & $62.24$ & $63.16$ & $66.52$ & $62.42$ & $57.80$ & $39.78$\\
\rowcolor{tabstripe}
TAEW2.2 encoder~\citeyearpar{boerbohan2025taehv} & $\mathbf{1.49\text{M}}$ & $\mathbf{8.9}$ & $61.93$ & $62.86$ & $65.82$ & $61.59$ & $57.37$ & $36.27$\\
\rowcolor{tabours}
\project \textbf{encoder} & $5.47\text{M}$ & $14.8$ & $\mathbf{62.48}$ & $\mathbf{63.42}$ & $\mathbf{67.12}$ & $\mathbf{62.58}$ & $\mathbf{58.66}$ & $\mathbf{32.68}$\\
\bottomrule
\end{tabularx}
\end{table}

\begin{table}[t]
\centering
\caption{\textbf{Teacher structure guidance sweep on the body-shape conflict suite.}
Evaluated on the $24$-step Stage-1 bidirectional model at $\alpha=1$ with text guidance $w_c=3.5$ across $256$ clips, varying the structure guidance weight $w_s$ in \cref{eq:teacher}. Motion Amp.\ is the ratio of rendered to reference RMS limb motion. Best in bold.}
\label{tab:app-guidance}
\tablefont
\setlength{\tabcolsep}{2.4pt}
\renewcommand{\arraystretch}{1.14}
\begin{tabularx}{\linewidth}{l *{5}{>{\centering\arraybackslash}X}}
\toprule
\rowcolor{tabhead}
\resulthead{Structure guidance setting} & \resulthead{Identity\\Sim.$\uparrow$} & \resulthead{Person\\Det.$\uparrow$} & \resulthead{Motion\\Amp.} & \resulthead{Head-Body\\Err.$\downarrow$} & \resulthead{Limb\\Corr.$\uparrow$}\\
\midrule
\rowcolor{tabours}
\textbf{Decoupled, weak ($w_s=0.5$, default)} & $\mathbf{0.8953}$ & $0.9606$ & $0.8187$ & $0.0702$ & $0.7274$\\
\midrule
No structure guidance ($w_s=0$) & $0.8907$ & $\mathbf{0.9712}$ & $0.8044$ & $0.0723$ & $0.7162$\\
\rowcolor{tabstripe}
Decoupled, moderate ($w_s=2.0$) & $0.8891$ & $0.9419$ & $0.8450$ & $\mathbf{0.0671}$ & $\mathbf{0.7381}$\\
Decoupled, strong ($w_s=4.0$) & $0.8702$ & $0.9251$ & $0.8738$ & $0.0680$ & $0.7304$\\
\rowcolor{tabstripe}
Merged with text guidance & $0.8786$ & $0.9333$ & $0.8721$ & $0.0694$ & $0.7332$\\
\bottomrule
\end{tabularx}
\end{table}

\noindent\textbf{Choice of Structure Encoder.}
To test whether an off-the-shelf lightweight autoencoder can replace our trained
structure encoder, \cref{tab:app-encoder} compares Wan 3D VAE, the $1.49$M
TAEW2.2 encoder, and our $5.47$M encoder on the $24$-step Stage-1 model under
identical 3D-VAE decoding. Although TAEW2.2 is the fastest at $8.9$\,ms, it
lowers WorldDraft Overall to $61.93$ and retains higher colour leakage at
$36.27$. Our encoder cuts encoding latency from $404.9$ to $14.8$\,ms relative
to Wan 3D VAE while achieving the highest WorldDraft Overall at $62.48$ and
lowering detailed colour leakage from $39.78$ to $32.68$.

\noindent\textbf{Teacher Structure Guidance.}
Weak decoupled structure guidance provides the best balance between anatomical
fidelity and character identity. \Cref{tab:app-guidance} sweeps the teacher
structure guidance weight $w_s$ on our body-shape conflict suite. Raising $w_s$
to $2.0$ or $4.0$, or merging structure guidance with text CFG, pulls motion
toward the coarse reference and degrades both identity similarity and person
detection, whereas disabling structure guidance at $w_s=0$ increases
head-to-body ratio error from $0.0702$ to $0.0723$. We therefore set $w_s=0.5$
in \cref{eq:teacher}, where identity similarity peaks at $0.8953$.

\reportreferences{main}
\end{document}